\documentclass[a4paper,fleqn]{cas-sc}

\usepackage[numbers]{natbib}
\usepackage{tikz}
\usepackage{booktabs}
\usepackage{multirow}
\usepackage{float}
\usepackage{xcolor}
\usepackage{amssymb}

\def\tsc#1{\csdef{#1}{\textsc{\lowercase{#1}}\xspace}}
\tsc{WGM}
\tsc{QE}

\begin{document}
\let\WriteBookmarks\relax
\def\floatpagepagefraction{1}
\def\textpagefraction{.001}

\shorttitle{Diffusion-Based Data Augmentation for Grapevine Disease Classification via Three-Level Token Conditioning}    

\shortauthors{R. Pascual et al.}  

\title [mode = title]{Diffusion-Based Data Augmentation for Grapevine Disease Classification via Three-Level Token Conditioning}

\author[upna]{Ruben~Pascual}[orcid=0009-0002-5250-8554]

\cormark[1]

\ead{ruben.pascual@unavarra.es}

\credit{Conceptualization, Data Curation, Formal analysis, Investigation, Methodology, Software, Validation, Visualization, Writing - Original Draft}

\author[rioja,icvv]{Inés~Hernández}[orcid=0000-0003-3093-8238]

\ead{ines.hernandez@unirioja.es}

\credit{Conceptualization, Data Curation, Formal analysis, Investigation, Methodology, Software, Validation, Visualization, Writing - Original Draft}

\author[granada]{Salvador~Gutiérrez}[orcid=0000-0002-8205-9772]
\ead{salvaguti@decsai.ugr.es}

\credit{Funding acquisition, Project administration, Resources}

\author[rioja,icvv]{Javier~Tardaguila}[orcid=0000-0002-6639-8723]
\ead{javier.tardaguila@unirioja.es}

\credit{Funding acquisition, Project administration, Resources}

\author[utad]{Pedro~Melo-Pinto}[orcid=0000-0001-8257-0143]
\ead{pmelo@utad.pt}

\credit{Conceptualization, Funding acquisition, Methodology, Project administration, Resources, Supervision, Writing - Review \& Editing}

\author[upna]{Daniel~Paternain}[orcid=0000-0002-5845-887X]
\ead{daniel.paternain@unavarra.es}

\credit{Conceptualization, Funding acquisition, Methodology, Project administration, Resources, Supervision, Writing - Review \& Editing}

\author[upna]{Mikel~Galar}[orcid=0000-0003-2865-6549]
\ead{mikel.galar@unavarra.es}

\credit{Conceptualization, Funding acquisition, Methodology, Project administration, Resources, Supervision, Writing - Review \& Editing}

\affiliation[upna]{organization={Institute of Smart Cities (ISC) and Department of Statistics, Computer Science and Mathematics, Public University of Navarre (UPNA)},%
            addressline={Campus Arrosadia}, 
            city={Pamplona},
            postcode={31006}, 
            state={Navarre},
            country={Spain}}
\affiliation[rioja]{organization={Televitis Research Group, University of La Rioja},
            addressline={Avenida de La Paz, 93-103}, 
            city={Logroño},
            postcode={26006}, 
            state={La Rioja},
            country={Spain}}
\affiliation[icvv]{organization={Institute of Grapevine and Wine Sciences (University of La Rioja, Consejo Superior de Investigaciones Científicas, Gobierno de La Rioja)},
            addressline={Ctra. de Burgos Km. 6}, 
            city={Logroño},
            postcode={26007}, 
            state={La Rioja},
            country={Spain}}
\affiliation[granada]{organization={Department of Computer Science and Artificial Intelligence (DECSAI), Andalusian Research Institute in Data Science and Computational Intelligence (DaSCI), University of Granada},
            addressline={Campus Aynadamar}, 
            city={Granada},
            postcode={18014},
            state={Andalusia},
            country={Spain}}
\affiliation[utad]{organization={Centre for the Research and Technology of Agroenvironmental and Biological Sciences, CITAB, Inov4Agro, Universidade de Trás-os-Montes e Alto Douro, UTAD},
            addressline={Quinta de Prados}, 
            city={Vila Real},
            postcode={5000-801}, 
            state={Vila Real},
            country={Portugal}}

\cortext[1]{Corresponding author}

\begin{abstract}
Limited access to annotated field images constrains deep learning for plant disease classification. Diffusion models offer a promising approach to expanding training datasets, but pretrained models may struggle to reproduce specialized disease symptoms without domain-specific adaptation. In this work, we propose DB3T, a three-level multi-token fine-tuning strategy for diffusion-based data augmentation in grapevine disease classification. The strategy assigns separate conditioning tokens to shared grapevine leaf characteristics, health conditions, and instance-specific morphology. This design learns all target classes within a single diffusion model and supports class-conditioned generation with diverse leaf appearances. We evaluate DB3T against single-token and two-level diffusion fine-tuning strategies, classical augmentation methods, GAN-based generation, and the diffusion-based dataset generation method DataDream, using convolutional and transformer-based classifiers at three input resolutions. Experiments cover healthy leaves and leaves affected by downy mildew or spider mite, with evaluation restricted to held-out leaf crops extracted from field-acquired canopy images. Training exclusively on synthetic images yields lower balanced accuracy than training on real images, whereas adding DB3T-generated samples to the real training set at a 1:1 ratio improves balanced accuracy with both classifiers (by 0.020–0.034 with ResNet-18 and by 0.009–0.011 with ViT-Tiny) and at all evaluated resolutions, outperforming all other evaluated augmentation methods. These results support the jointly trained three-level conditioning as an effective approach to generating complementary training data for grapevine disease classification.

\end{abstract}


\maketitle

\section{Introduction}\label{sec:introduction}

Deep learning models have achieved remarkable success across numerous domains, yet their performance remains critically dependent on the availability of large-scale, well-annotated datasets. In many specialized fields, however, the creation of such datasets is severely bottlenecked by the logistical challenges of data collection and the necessity for expert-level labeling. This often results in low-diversity datasets where the available information fails to represent the full spectrum of real-world variability. This limitation is particularly relevant in agriculture, especially for plant disease classification under field conditions. In this domain, early identification of crop diseases is economically critical~\cite{Lee2023}, yet the acquisition of high-quality field data is systematically hindered by the need for costly expert annotation~\cite{Barbedo2018, Mohanty2016}, as well as by the uncontrolled illumination and visual complexity of real-world field environments, which further limit the diversity and representativeness of collected samples. %

Researchers have historically addressed these constraints through data augmentation, relying on techniques such as geometric transformations, photometric adjustments, and sample-mixing strategies like MixUp~\cite{zhang2017MixUpERM} and CutMix~\cite{yun2019CutMixRSTSCLF}. While these methods have proven effective across diverse tasks~\cite{kumarImageDataAugmentation2024}, they are ultimately bound by the underlying distribution of the training set, as they can only generate variations of captured data rather than synthesizing genuinely novel visual content. Generative models offer an alternative by synthesizing new training samples that can complement the information available in the original dataset. Initial efforts centered on Generative Adversarial Networks (GANs)~\cite{goodfellow2014GenerativeAN}, although training instability, mode collapse, and discriminator overfitting can limit their effectiveness when learning from small, specialized datasets~\cite{salimans2016ImprovedTTGa, arjovsky2017PrincipledMTGANa}. %

Diffusion models have emerged as an alternative to adversarial approaches, demonstrating strong capabilities for high-quality and diverse image synthesis~\cite{dhariwal2021DiffusionMBGIS, rombach2022HighResolutionISLDMb}. However, training a high-quality diffusion model from scratch is generally impractical for specialized applications because it requires substantial computational resources and large-scale datasets. To address this limitation, current approaches use pretrained foundation models such as Stable Diffusion~\cite{rombach2022HighResolutionISLDMb} and FLUX~\cite{blackforestlabs2025FLUX}, which encode broad visual knowledge. Nevertheless, although these models are powerful, they may still struggle to synthesize specialized content, such as plant disease symptoms, when it is underrepresented in their pretraining data. Domain-specific fine-tuning can help address this limitation.

Most current efforts to achieve this adaptation rely on strategies such as DreamBooth~\cite{ruiz2023DreamBoothFTTDMSG} and Textual Inversion~\cite{gal2023ImageWOWPTGUTI}. These methods associate a new visual concept with a unique textual identifier, or ``token'', allowing the model to learn that concept from only a few examples. However, when training images contain several types of semantic information, a single token may merge shared and instance-specific characteristics. Recent multi-token approaches~\cite{pascual2026FewshotMDLSCG} address this limitation by assigning separate identifiers to different types of information. In artistic style learning~\cite{pascual2026FewshotMDLSCG}, for example, a shared token can represent the common style, while instance-specific tokens represent individual characters, encouraging the model to capture these factors separately.

Yet directly transferring this two-level strategy to grapevine disease classification provides separate conditioning for shared leaf characteristics and instance-specific morphological variations, but not for health conditions. Each grapevine image combines characteristics common to grapevine leaves, symptoms associated with a particular health condition, and morphological variations specific to an individual leaf. Applying the two-level strategy independently to each health condition would require a separate diffusion model per class, preventing domain-level information from being shared across classes during fine-tuning. To address this limitation, we propose a new fine-tuning formulation based on a three-level token-conditioning scheme. A shared domain-level token represents characteristics common to grapevine leaves, class-level tokens represent the different health conditions, and instance-level tokens account for variations in leaf shape, size, and orientation. As a result, a single diffusion model is fine-tuned jointly on all health conditions and can generate images of a selected condition while varying the morphology of individual leaves.

Based on this formulation, we hypothesize that representing domain, class, and instance-level information with separate tokens will produce class-specific synthetic images that are more effective as complementary training data for classifier generalization under real-world field conditions. Accordingly, the central objective of this work is to determine whether incorporating these synthetic images into the training set can improve grapevine disease classification. To address this objective, we formulate the following research questions:

\begin{itemize}
    \item RQ1: Does the proposed three-level token-conditioning scheme provide more useful synthetic training data than earlier diffusion fine-tuning strategies?

    \item RQ2: How does the proportion of synthetic data added to the real training set affect classification performance?
    
    \item RQ3: Does the proposed diffusion-based data augmentation strategy outperform classical augmentation techniques, GAN-based generation, and diffusion-based dataset generation?

    \item RQ4: Are the classification gains obtained with the proposed data augmentation strategy maintained across different classifier architectures?
\end{itemize}

The remainder of this paper is organized as follows. Section~\ref{sec:related_work} reviews background on diffusion models and fine-tuning techniques. Section~\ref{sec:methodology} presents our three-level multi-token approach. Section~\ref{sec:experimentalFrame} describes the experimental framework, dataset, and implementation details. Section~\ref{sec:results} presents results from the experiments. Section~\ref{sec:discussion} discusses these findings and their limitations, and Section~\ref{sec:conclusion} concludes with the main contributions and future research directions. Appendix~\ref{sec:appendix_gallery} provides additional examples of synthetic images.

\section{Background}
\label{sec:related_work}

\subsection{Deep Learning in Plant Disease Classification}

In the last decade, automated plant disease classification has undergone a significant evolution. Initial efforts using classical methods, such as color space transformations and morphological operations~\cite{Barbedo2014Automatic}, demonstrated promising results under controlled conditions. Subsequently, more sophisticated techniques like hyperspectral imaging combined with logistic regression enabled the detection of early-stage physiological changes~\cite{Appeltans2021}. More recently, Convolutional Neural Networks (CNNs) have achieved remarkable success in laboratory settings, with studies demonstrating the accurate identification of dozens of plant diseases across multiple species~\cite{Ferentinos2018}. However, deploying these models in real-world field conditions remains challenging due to uncontrolled illumination, complex backgrounds, and occlusions; furthermore, there is a critical scarcity of large-scale, well-annotated field datasets~\cite{Barbedo2018}.

The time-consuming and costly nature of data collection and annotation in agricultural settings, combined with inherent class imbalances where certain diseases occur sporadically, significantly hinders the development of robust classification systems~\cite{Mohanty2016, Thakur2022}. Grapevine exemplifies these challenges; as a globally important crop, it is susceptible to multiple stress factors including spider mite and downy mildew~\cite{Galet1996}. Differentiating between these conditions is particularly arduous because both produce highly similar early symptoms, appearing as yellowish spots on the leaf surface~\cite{Wilcox2015}. This visual similarity makes accurate differentiation difficult when both conditions coexist in the same vineyard. To address this, researchers have explored diverse automated solutions, ranging from early image analysis utilizing BP neural networks~\cite{zhuIdentificationGrapeDiseases2020} to modern YOLO-based frameworks for assessing biophysical lesions~\cite{pinheiro2023DeepLYSGBDABL} and specialized pipelines designed for variable field environments~\cite{gutierrez2021DeepLDDMSMGFC}. More recently, deep semantic segmentation has also been used to localize downy mildew symptoms in high-resolution grapevine canopy images acquired under field conditions~\cite{hernandez2025EarlyDDMVUDNNSSa}. However, regardless of their architectural sophistication, all of these deep learning frameworks remain fundamentally constrained by the limited size and diversity of available field datasets. These limitations motivate the exploration of data augmentation (DA) strategies to synthetically expand the training distribution, as discussed in the following subsections.

\subsection{Data Augmentation Techniques}\label{subsec:dataaugment}

To improve model generalization and mitigate the risks of overfitting in small datasets, data augmentation has become a fundamental component of deep learning pipelines~\cite{shorten2019SurveyIDADL}. Traditional strategies typically begin with photometric and geometric adjustments. Photometric transformations, such as varying brightness, contrast, and saturation, enhance robustness against the illumination changes common in field-acquired data~\cite{taylor2018ImprovingDLGDA}, while geometric operations like rotations and flips account for varying camera orientations. Methods such as TrivialAugment~\cite{mullerTrivialAugmentTuningFreeStateoftheArt2021}  automate augmentation by randomly selecting a transformation and its magnitude for each training image.

Beyond these individual transformations, sample-mixing strategies offer more aggressive alternatives for diversifying the training distribution. Techniques such as MixUp~\cite{zhang2017MixUpERM}, CutMix~\cite{yun2019CutMixRSTSCLF}, and TransMix~\cite{chenTransMixAttendMix2022} generate composite samples from pairs of training images. By forcing the model to learn from interpolated or combined visual content, these methods encourage feature invariance and can improve performance in data-scarce scenarios. Other approaches modify pixel-level distributions to address environmental variability. Histogram matching (HM), traditionally used for global color normalization~\cite{galar2020SuperResolutionSIUCNNRGTD, sun2025RestoringIAWCHT}, has also been applied as a data augmentation strategy by transferring color and intensity distributions between training images, exposing the model to a wider range of illumination conditions~\cite{pascual2026EvaluatingHM}. 

\begin{figure}[pos=!htbp]
    \centering
    \includegraphics[width=\linewidth]{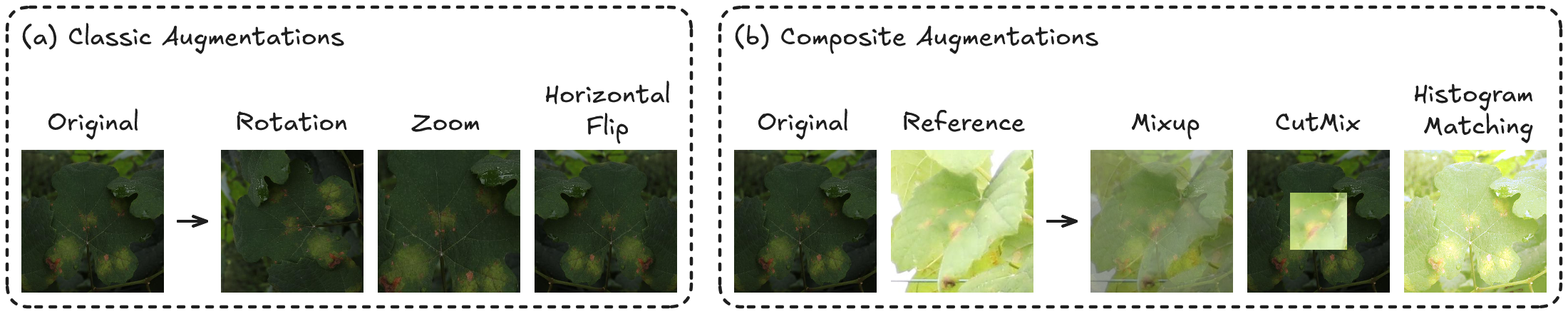}
    \caption{Comparison of data augmentation strategies applied to a leaf image: (a) Classic augmentations, and (b) Composite augmentations involving multi-sample mixing and distribution alignment (histogram matching).}
    \label{fig:augmentations_comparison}
\end{figure}

To better visualize the distinctions between some of these techniques, the progression from individual pixel-level transformations to more complex distribution-based and multi-sample composite strategies is illustrated in Figure~\ref{fig:augmentations_comparison}.

\subsection{Generative Adversarial Networks and Image-to-Image Translation}

Traditional data augmentation strategies, which rely on transformations or linear interpolations of existing samples, are inherently constrained to the feature space of the original dataset. To address this limitation, Generative Adversarial Networks (GANs) emerged as a framework capable of synthesizing novel samples that approximate the underlying distribution of real data. GANs utilize a minimax game where a generator and a discriminator are trained in competition to model complex visual manifolds~\cite{goodfellow2014GenerativeAN}. Despite their ability to synthesize high-fidelity samples, early GAN architectures were frequently plagued by training instabilities, such as gradient vanishing and mode collapse, where the model produces limited or repetitive variations~\cite{Gulrajani2017}. Subsequent advancements sought to stabilize this process; for instance, the Wasserstein GAN (WGAN)~\cite{Arjovsky2017WGAN} redefined the loss function using Earth Mover's distance to improve convergence, while StyleGAN~\cite{karras2019StyleBasedGA} introduced a style-based generator architecture capable of disentangling latent factors to produce high-resolution, photorealistic images. StyleGAN-XL~\cite{sauerStyleGANXLScalingStyleGAN2022} subsequently scaled the StyleGAN architecture to larger and more diverse datasets.

Whereas these models generate images from latent representations, image-to-image translation methods use an existing image as input and transform it from a source domain into a corresponding target-domain image while preserving its main content and structure. The pix2pix framework~\cite{Isola2017} used conditional GANs (cGANs) to generate target-domain images conditioned on specific input images, although it required paired examples from both domains. CycleGAN~\cite{Zhu2017} alleviated this requirement by introducing cycle-consistency constraints, enabling translation between domains without paired training data. More recent variants, such as Sa-CyGAN~\cite{kang2020UnsupervisedITSN}, incorporate self-attention mechanisms to capture long-range dependencies and global structural information in the translated images. This approach has subsequently been adapted to agricultural data augmentation~\cite{Liu2024}.

\subsection{Diffusion Models and Subject-Driven Fine-Tuning}

Diffusion models have emerged as a powerful class of generative models, achieving state-of-the-art results in image synthesis~\cite{ho2020DenoisingDPM,dhariwal2021DiffusionMBGIS}. Unlike adversarial frameworks, these models learn to reconstruct data by iteratively removing noise from a Gaussian distribution. Early diffusion models commonly employed U-Net-based denoising networks~\cite{ho2020DenoisingDPM}, whereas more recent text-to-image systems also use transformer-based architectures. Regardless of the denoising architecture, performing this iterative process directly in pixel space can be computationally expensive. Latent diffusion models address this limitation by operating within a compressed latent space~\cite{rombach2022HighResolutionISLDMb}.

Whether operating in pixel or latent space, text-to-image diffusion models use representations of textual descriptions to guide image generation, commonly obtained through pretrained text encoders such as CLIP~\cite{radford2021LearningTVMNLS} and T5~\cite{raffel2019ExploringLTLUTT}. Representative models include DALL-E 3~\cite{betker2023ImprovingIGBC}, Imagen~\cite{saharia2022PhotorealisticTDMDLUa}, and FLUX~\cite{blackforestlabs2025FLUX}, alongside the Stable Diffusion family, including SDXL~\cite{podell2024SDXLILDMHIS} and Stable Diffusion 3~\cite{esser2024ScalingRFTHISc}. However, while these pretrained foundation models possess extensive general visual knowledge, they struggle to accurately synthesize highly specialized concepts, such as specific artistic styles or disease symptoms, without dedicated adaptation.

To bridge this gap, various fine-tuning and customization techniques have been developed. Explicit visual conditioning methods, such as ControlNet~\cite{zhang2023AddingCCTDM} and T2I-Adapter~\cite{mou2024T2IAdapterLADOMCATDM}, enable precise spatial control through structural inputs like edge maps or sketches. Alternatively, embedding optimization approaches, including Textual Inversion~\cite{gal2023ImageWOWPTGUTI} and MC-TI~\cite{wang2025MultiClassTSYSC}, learn new concepts by optimizing text embeddings while keeping the base model weights frozen. Other techniques, such as Custom Diffusion~\cite{kumari2023MultiConceptCTD}, update selected parameters of diffusion models to learn new visual concepts. Beyond diffusion, StyleDrop~\cite{sohn2023StyleDropTGAS} learns artistic styles by fine-tuning a small subset of parameters in the Muse text-to-image transformer. Among these approaches, DreamBooth~\cite{ruiz2023DreamBoothFTTDMSG} has emerged as one of the most widely adopted methods due to its effectiveness in learning specific, high-fidelity subjects from a highly limited number of examples.

DreamBooth enables the integration of new visual concepts by fine-tuning the model to associate a target subject with a unique textual identifier. The training process involves two key components. First, a rare token (e.g., \texttt{[V]}) is bound to the target subject using prompts of the form ``a \texttt{[V] [class noun]}'', where \texttt{[class noun]} represents a general category (e.g., leaf). This leverages the model's prior knowledge of the class while isolating the specific instance. Second, to prevent the model from overfitting to the training images and forgetting its prior knowledge of the broader category, DreamBooth employs class-specific regularization. A set of images representing the general class is generated using the pretrained model and included in the training process alongside the subject-specific images. This dual objective encourages the model to learn the new subject while preserving its ability to generate diverse instances of the class. While standard DreamBooth requires full model fine-tuning, which can be computationally expensive, this limitation is effectively mitigated in modern pipelines through parameter-efficient fine-tuning (PEFT) techniques such as LoRA~\cite{hu2021LoRALALLM}, LoHA~\cite{yeh2023NavigatingTCLFME}, or DyLoRA~\cite{valipour2023DyLoRAPTPMUDSLA}, which update only a small subset of parameters while maintaining comparable performance.

Beyond subject-driven personalization, diffusion models have also been used to generate synthetic training data for downstream classification tasks~\cite{azizi2023SyntheticDDMIIC,kim2024DataDreamFGDG}. Among these approaches, DataDream~\cite{kim2024DataDreamFGDG} addresses a setting close to ours, adapting a pretrained diffusion model to a target dataset from a few real examples per class. It uses LoRA, considering both class-specific adapters and a single shared adapter trained jointly on all classes. Generation is conditioned on textual prompts containing the class names. Unlike DreamBooth, DataDream applies LoRA to both the denoising network and the text encoder and omits the prior-preservation loss, which the authors found to hinder adaptation to the target data. The shared adapter is intended to transfer common characteristics across classes, which is particularly relevant when classes share a common appearance and differ only in subtle details. However, because each class is represented only through its name, generation relies on the pretrained model's understanding of that name, which may be limited for ambiguous or underrepresented concepts, and the formulation includes no explicit conditioning for variations between individual instances.

Focusing on the structure of textual conditioning, Pascual et al.~\cite{pascual2026FewshotMDLSCG} introduced a multi-token adaptation of DreamBooth that utilizes LoRA and clustering-based token assignment to decouple specific instance identities from shared stylistic features in few-shot scenarios. However, this two-level formulation does not provide separate conditioning for domain-level characteristics, class-specific features, and instance-level variations when all three coexist in the data. Explicitly distinguishing these factors within a single model motivates the three-level conditioning scheme proposed in this work, which is particularly relevant to specialized domains where these distinctions matter, such as grapevine disease classification.

\section{Methodology} 
\label{sec:methodology}

This section presents our three-level multi-token fine-tuning strategy for adapting a pretrained diffusion model to class-conditioned data augmentation. We first review the two-level multi-token DreamBooth formulation for artistic style learning, which provides the basis for our approach. We then introduce the proposed three-level formulation, in which shared leaf characteristics, health conditions, and instance-specific morphological variations are represented by separate tokens within a single jointly trained model. 

\subsection{Two-Level Multi-Token DreamBooth for Style Learning}

The two-level multi-token formulation proposed in~\cite{pascual2026FewshotMDLSCG} extends DreamBooth from subject-driven personalization to artistic style learning. Whereas DreamBooth associates a learned identifier with a particular subject, style learning aims to capture visual characteristics shared across images depicting different characters. When a single learned identifier is used for this purpose, the conditioning provides no explicit indication of which characteristics correspond to the common style and which are specific to the depicted characters. The two-level method therefore makes this distinction explicit in the training prompts through a multi-token conditioning strategy.

\vspace{6pt}
\noindent\textbf{Conditioning and prompt construction.}
For each reference image, the method constructs a training prompt following the template \texttt{``a [char\_tk] [style\_tk] style''}. The two conditioning tokens included in this prompt have different scopes within the reference set:

\begin{itemize}
    \item \textbf{Shared style token (\texttt{[style\_tk]}):}
    An identifier shared across all training images and intended to represent their common stylistic characteristics.
    
    \item \textbf{Individual character tokens (\texttt{[char\_tk]}):}
    Instance-specific identifiers assigned to the individual characters in the reference set.
\end{itemize}

In this prompt, the word \textit{``style''} serves as the standard DreamBooth class descriptor (\texttt{[class noun]}), connecting the learned identifiers to the model's prior representation of the concept of style. Since \texttt{[style\_tk]} appears in every training prompt while each \texttt{[char\_tk]} is associated with a particular character, this construction encourages the model to associate characteristics shared across the reference set with the style token and character-specific information with the corresponding instance token.

\vspace{6pt}
\noindent\textbf{Fine-tuning and image generation.}
Before fine-tuning, the \texttt{[style\_tk]} identifier is selected from among the rarest tokens available in the model vocabulary to reduce interference with previously learned concepts. Then, the \texttt{[char\_tk]} identifiers are selected by applying $k$-means clustering to CLIP text embeddings of candidate tokens and choosing the token closest to each cluster centroid, promoting separation in the embedding space. Unlike standard DreamBooth, this formulation omits class-specific regularization to allow greater adaptation to the reference image set.

At inference time, the random-token generation strategy preserves \texttt{[style\_tk]} and replaces the character tokens used during training with randomly selected token identifiers not assigned during fine-tuning. This prompt construction is intended to produce new character variations while retaining the visual characteristics associated with the learned style.

\subsection{Three-Level Token Conditioning for Grapevine Disease Classification}

The two-level formulation reviewed above is designed to represent a shared factor and an instance-specific factor. Applying this scheme jointly to all health conditions would provide a token shared across the full dataset and individual instance tokens, but no separate conditioning signal for the health condition. Alternatively, applying the two-level formulation independently to each health condition would require fine-tuning a separate diffusion model for every class, preventing domain-level information from being shared across classes during fine-tuning. We therefore propose a three-level conditioning scheme in which domain, class, and instance-level information are each represented in the training prompts.

\vspace{6pt}
\noindent\textbf{Conditioning and prompt construction.}
For each training image, the proposed scheme constructs a prompt following the template \texttt{``a picture of [instance\_tk] [condition\_tk] \texttt{[grapevine\_tk]} leaf''}. The three conditioning tokens included in this prompt have different scopes within the training set:

\begin{itemize}
    \item \textbf{Grapevine leaf token (\texttt{[grapevine\_tk]}):}
    An identifier shared across all training images and intended to represent visual characteristics common to grapevine leaves, regardless of their health condition.

    \item \textbf{Class-condition tokens (\texttt{[condition\_tk]}):}
    One identifier per health condition, shared across all training images in the corresponding class and intended to represent its characteristic visual appearance.

    \item \textbf{Instance tokens (\texttt{[instance\_tk]}):}
    An identifier assigned to each individual training image and intended to represent instance-specific morphological characteristics such as leaf shape, size, and orientation.
\end{itemize}

\begin{figure}[pos=!htbp]
    \centering
    \includegraphics[width=\linewidth]{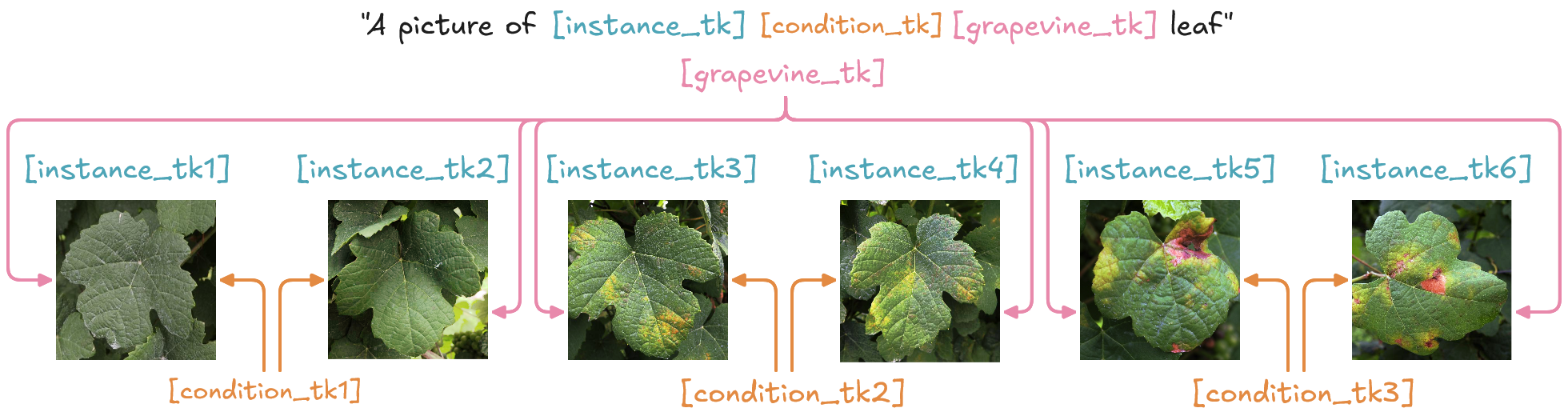}
    \caption{Three-level token assignment used to construct the training prompts. The \texttt{[grapevine\_tk]} identifier is shared across the complete dataset, each \texttt{[condition\_tk]} identifier is shared among images belonging to the same health condition, and each training image is assigned an individual \texttt{[instance\_tk]}.}
    \label{fig:diseaseTokenAssign}
\end{figure}

In this prompt, the word \textit{``leaf''} serves as the standard DreamBooth class descriptor (\texttt{[class noun]}), connecting the learned identifiers to the model's prior representation of leaves. The different scopes of the three tokens are designed to encourage the model to associate characteristics shared across the complete dataset with \texttt{[grapevine\_tk]}, health-condition information with the corresponding \texttt{[condition\_tk]}, and image-specific morphology with \texttt{[instance\_tk]}. Figure~\ref{fig:diseaseTokenAssign} illustrates the token assignment and prompt construction.

\vspace{6pt}
\noindent\textbf{Fine-tuning and image generation.}
Before fine-tuning, the \texttt{[grapevine\_tk]}, \texttt{[condition\_tk]}, and \texttt{[instance\_tk]} identifiers are selected sequentially from among the rarest tokens available in the model vocabulary. Unlike the two-level formulation, clustering-based token assignment is not used here because Stable Diffusion 3.5 Medium~\cite{stabilityai2024StableD3M} relies on three text encoders with distinct embedding spaces, making a common clustering criterion not directly applicable. As in the two-level multi-token formulation, class-specific regularization is omitted to allow greater adaptation to the grapevine training set.  Since the fine-tuned model is used only to generate images of the target domain, preserving its ability to generate generic leaves is not required, and both the two-level formulation~\cite{pascual2026FewshotMDLSCG} and DataDream~\cite{kim2024DataDreamFGDG} reported that omitting prior preservation improved fidelity to the target data and downstream performance.

At inference time, synthetic images are generated using prompts of the form \texttt{``a picture of [random\_tk] [condition\_tk] [grapevine\_tk] leaf''}, where \texttt{[random\_tk]} is a rare token not assigned during fine-tuning and placed in the instance-token position. The grapevine token is preserved, while the condition token is selected according to the health class to be generated. Replacing the training instance tokens with these identifiers is intended to introduce new morphological variations while retaining the conditioning associated with the selected health condition. By controlling the selected \texttt{[condition\_tk]} and the number of generated samples, synthetic training sets with the desired class proportions can be constructed.

\section{Experimental Framework}
\label{sec:experimentalFrame}

This section describes the experimental framework used to evaluate the proposed token-conditioning scheme for diffusion-based data augmentation in grapevine disease classification. The first two experiments use ResNet-18 to compare single-token, two-level, and three-level conditioning schemes, analyze the effect of synthetic-data proportions, and benchmark the proposed approach against other augmentation methods. These analyses are then repeated with a Vision Transformer to assess whether the findings remain consistent across the two classifier architectures. We first describe the dataset (Section~\ref{sec:dataset_prep}) and the common evaluation protocol (Section~\ref{sec:evaluation_protocol}), followed by the experimental design (Section~\ref{sec:experimentalDes}) and implementation details (Section~\ref{sec:implDetails}).

\subsection{Dataset Description}
\label{sec:dataset_prep}

The dataset used in this study comprises grapevine leaf images collected from three commercial vineyards in the Basque Country, Spain, during the 2019 and 2021 seasons. It covers three classes: healthy leaves, leaves with downy mildew symptoms, and leaves with spider mite symptoms. The samples originate from two image acquisition settings:

\begin{itemize} 
    \item \textbf{Leaf-focused images:} These images belong to a dataset originally acquired and described in~\cite{gutierrez2021DeepLDDMSMGFC}. They were manually captured using a high-resolution RGB camera, with individual leaves centered to provide clear views of the symptoms associated with each class.

    \item \textbf{Canopy-derived images:} These samples come from a dataset extension collected under field conditions for this study. The original canopy images were acquired continuously using a mobile phenotyping platform. Expert-annotated bounding boxes were used to delineate symptomatic and healthy leaves, which were then extracted as individual samples.
\end{itemize}

\begin{figure}[pos=!htbp]
    \centering
    \resizebox{0.7\linewidth}{!}{%
        \begin{tikzpicture}[picture format/.style={inner sep=0.1pt,}]
            
              \node[picture format, outer sep=2] (O1) {\includegraphics[width=1.4in, height=1.4in]{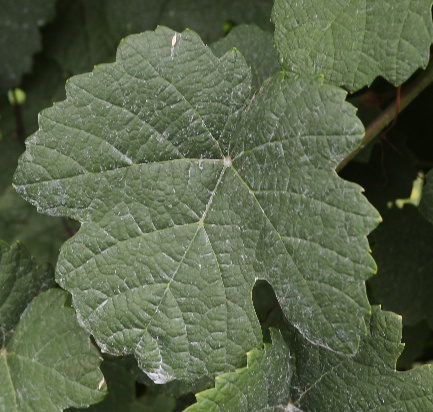}}; 
              \node[picture format,anchor=north west, outer sep=2] (O2) at (O1.north east) {\includegraphics[width=1.4in, height=1.4in]{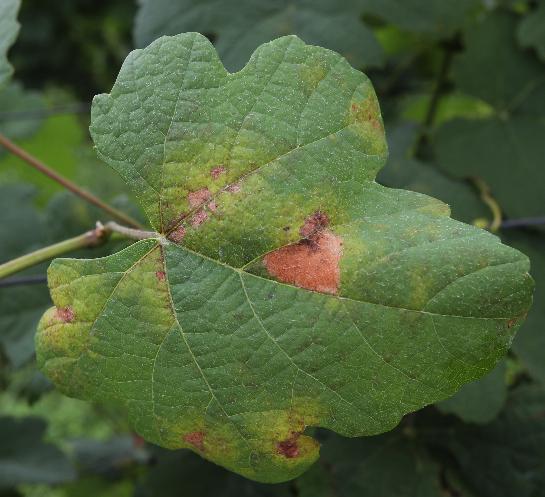}}; 
              \node[picture format,anchor=north west, outer sep=2] (O3) at (O2.north east) {\includegraphics[width=1.4in, height=1.4in]{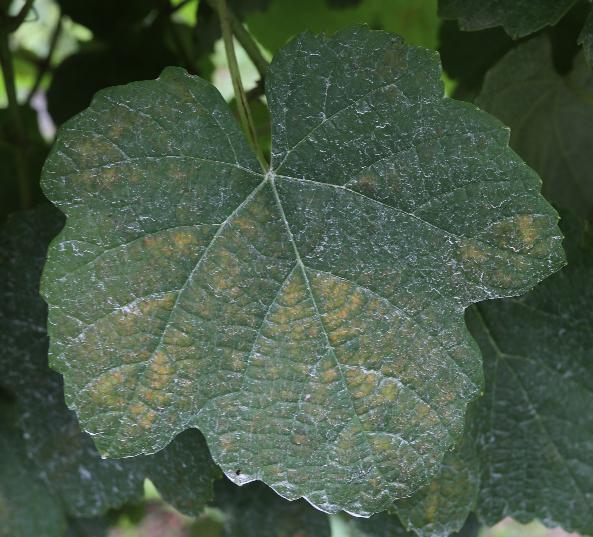}};
    
              \node[picture format,anchor=north, outer sep=2] (P1) at (O1.south){\includegraphics[width=1.4in, height=1.4in]{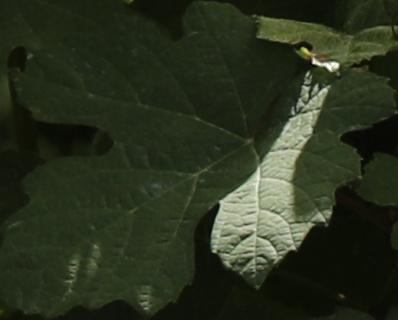}}; 
              \node[picture format,anchor=north west, outer sep=2] (P2) at (P1.north east) {\includegraphics[width=1.4in, height=1.4in]{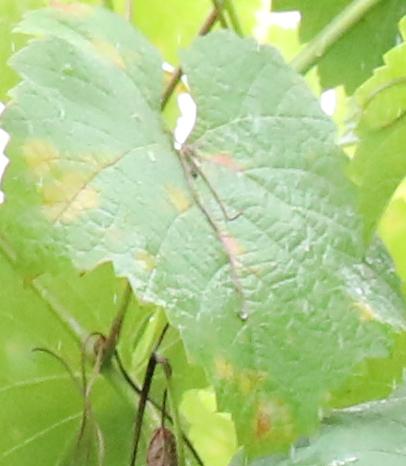}}; 
              \node[picture format,anchor=north west, outer sep=2] (P3) at (P2.north east) {\includegraphics[width=1.4in, height=1.4in]{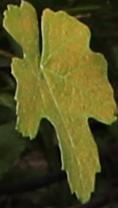}};
        
              \node[anchor=east, text width=1.5in] (T1) at (O1.west) {\large a) Leaf-focused};
              \node[anchor=east, text width=1.5in] (T2) at (P1.west) {\large b) Canopy-derived};
              \node[anchor=south] (H1) at (O1.north) {\large Healthy};
              \node[anchor=south] (H2) at (O2.north) {\large Downy mildew};
              \node[anchor=south] (H3) at (O3.north) {\large Spider mite};
          
        \end{tikzpicture}
    }
    \caption{Representative leaf samples from the grapevine dataset across target classes and acquisition types. Top row (a): high-resolution, leaf-focused images. Bottom row (b): leaves extracted from complex canopy scenes. Columns correspond to healthy leaves, leaves with downy mildew symptoms, and leaves with spider mite symptoms.}
    \label{fig:leaf-images-examples}
\end{figure}

As illustrated in Figure~\ref{fig:leaf-images-examples}, the two acquisition settings differ in their visual characteristics. Leaf-focused images are relatively homogeneous, with consistent framing and more uniform illumination conditions. In contrast, canopy-derived images exhibit greater variability in leaf orientation, spatial arrangement, and illumination, making their classification more challenging. This variability also makes them a relevant evaluation scenario, as they more closely represent the conditions encountered in real-world vineyard deployment.

In total, the dataset consists of 1469 samples with resolutions ranging from $100 \times 106$ to $1014 \times 851$ pixels. Of these, 841 are leaf-focused images and 628 are extracted from canopy images. Each leaf-focused image corresponds to a single, individually captured leaf, whereas the canopy-derived samples were extracted from 30 canopy images acquired during two field campaigns in two different vineyards. Each canopy image contains between 9 and 48 annotated leaves representing at least two health conditions. Since the canopy images were acquired without spatial overlap, each canopy-derived sample corresponds to a distinct leaf. The class distribution and representative examples are provided in Table~\ref{tab:leafTypeCount} and Figure~\ref{fig:leaf-images-examples}, respectively.

\begin{table}[pos=!htbp]
\caption{Distribution of the 1469 grapevine leaf images in the dataset, categorized by acquisition method (leaf-focused vs. canopy-derived) and health condition (Healthy, Downy mildew, and Spider mite).}
\label{tab:leafTypeCount}
\resizebox{0.7\linewidth}{!}{%
\begin{tabular}{@{}lrrrr@{}}
\toprule
\textbf{Image type} & \textbf{Healthy} & \textbf{Downy mildew} & \textbf{Spider mite} & \textbf{Total} \\ \midrule
Leaf-focused & 308 & 275 & 258 & 841  \\
Canopy-derived & 239 & 221 & 168 & 628 \\ \midrule
\textbf{Total} & 547 & 496 & 426  & 1469 \\ \bottomrule
\end{tabular}%
}
\end{table}

\subsection{Evaluation Protocol}
\label{sec:evaluation_protocol}

\begin{figure}[pos=!htbp]
    \centering
    \includegraphics[width=\linewidth]{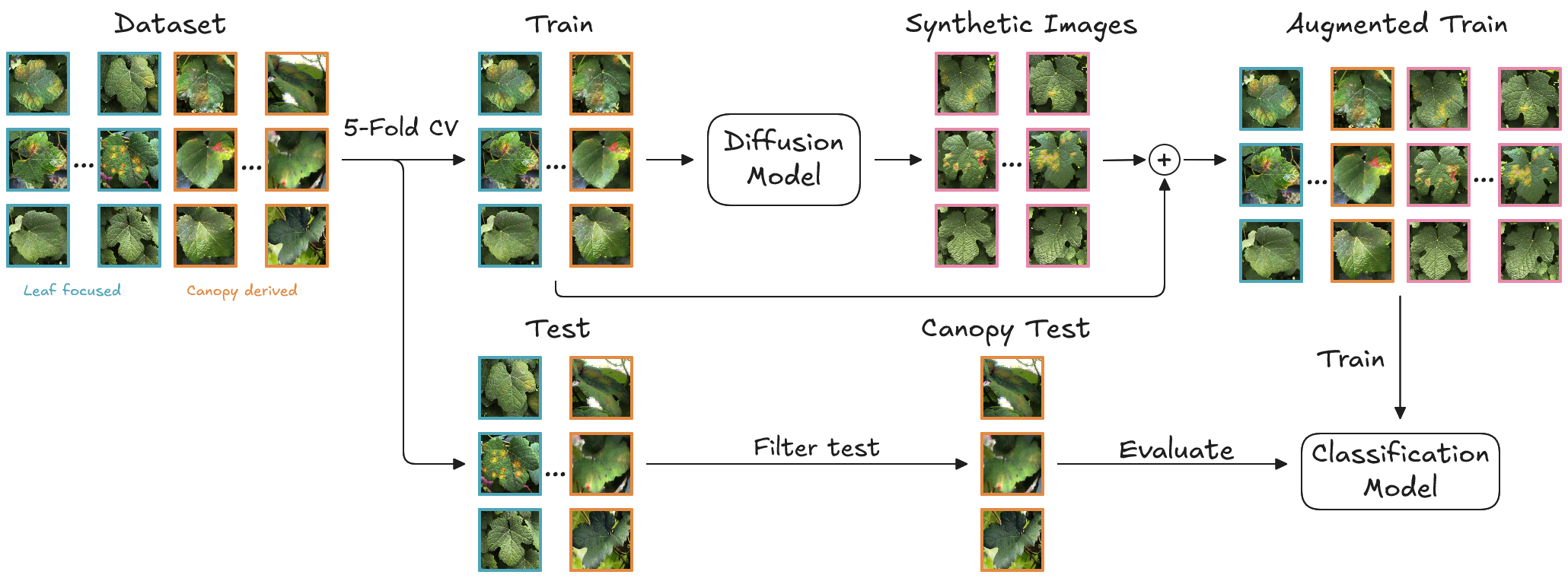}
    \caption{Overview of the evaluation protocol. The hybrid dataset containing leaf-focused and canopy-derived images is split using 5-fold cross-validation. The training split is used to train the generative model, which generates synthetic images to enrich the training set. The classifier is trained on this augmented dataset and evaluated exclusively on the filtered, canopy-derived-only test split.}
    \label{fig:evaluation_protocol}
\end{figure}

Figure~\ref{fig:evaluation_protocol} provides an overview of the evaluation protocol. 

To assess classifier generalization under challenging field conditions, we use five-fold cross-validation with stratified sampling to preserve the proportions of the three health classes and the two acquisition settings across folds. Folds are constructed at the leaf level. Since each canopy-derived sample corresponds to a distinct leaf and every canopy image contains leaves from two or three health conditions, the source image does not determine the class label. Training includes both acquisition types to combine clearly framed leaf examples with the greater visual variability of canopy-derived samples. For classifier training, a stratified 10\% of the real training partition of each fold is reserved as a validation subset for checkpoint selection. This subset contains only real images and is excluded from the training of both the classifiers and the generative models. Evaluation is performed exclusively on canopy-derived images from each held-out fold. These images provide a more challenging evaluation setting due to their greater variability in illumination, leaf orientation, and background, more closely reflecting the conditions encountered in vineyard applications. The same fold partitions are used across all experimental configurations.

Following our previous work~\cite{pascual2026EvaluatingHM}, HM is applied as a preprocessing step to reduce illumination-related variability. For each fold, the real training images and canopy-derived test images are matched to a fixed reference histogram obtained by averaging the RGB histograms of the real training images only.

Generative models are trained or fine-tuned independently for each fold, using only the preprocessed real training partition. For each generative configuration and fold, synthetic images are generated once, and the subsets required by each experimental configuration are drawn from this common set. These subsets are used either alone or combined with the corresponding real training images to train a classifier. Training on real images alone provides the reference baseline.

The reference classifier training pipeline combines basic geometric and photometric augmentations with dynamic HM~\cite{pascual2026EvaluatingHM}. Unlike the fixed preprocessing step, dynamic HM uses reference histograms sampled from the real training images before preprocessing, introducing illumination variability during training. The augmentation variants are described in Section~\ref{sec:experimentalDes}, and implementation details are provided in Section~\ref{sec:implDetails}.

Classification performance is assessed using balanced accuracy, computed as the mean recall across the three health classes. This metric gives equal weight to each class regardless of its frequency, accounting for the mild class imbalance in the dataset. Results are reported as the mean and standard deviation over 25 classifier training and evaluation runs, corresponding to five folds and five repetitions per fold. The five repetitions use different classifier training seeds, which are shared across all configurations.

\subsection{Experimental Design}
\label{sec:experimentalDes}

To address the four research questions introduced in Section~\ref{sec:introduction}, we design three experiments following the evaluation protocol described above. Experiment~1 addresses RQ1 and RQ2 by comparing single-token, two-level, and three-level conditioning schemes and analyzing the effect of the synthetic-data proportion. Experiment~2 addresses RQ3 by comparing the proposed approach with non-generative and generative augmentation baselines. These two experiments initially use ResNet-18 as the reference classifier. To address RQ4, Experiment~3 repeats both analyses with a Vision Transformer, assessing whether the findings remain consistent across the two classifier architectures. All experiments consider three classifier input resolutions: $128 \times 128$, $256 \times 256$, and $512 \times 512$ pixels.

\vspace{6pt}
\noindent\textbf{Experiment 1: Token-conditioning and synthetic-data proportion analysis.}
We compare three methods: standard single-token DreamBooth ($\text{DB}$), the two-level multi-token approach originally designed for artistic style learning ($\text{DB}^\text{2T}$), and our proposed three-level conditioning scheme ($\text{DB}^\text{3T}$). As summarized in Table~\ref{tab:ablationFactors}, these methods form a progressive ablation in which consecutive configurations differ in a limited set of design factors. The transition from $\text{DB}$ to $\text{DB}^\text{2T}$ removes prior-preservation regularization and introduces shared and instance-level tokens while retaining one model per health condition. The transition from $\text{DB}^\text{2T}$ to $\text{DB}^\text{3T}$ replaces the per-class models with a single model trained jointly on all health conditions, in which the condition is represented by a dedicated token. Comparing these configurations therefore shows whether improvements already appear when regularization is removed and multi-token conditioning is used within per-class models, or only with the jointly trained three-level formulation. The joint training and the condition token are evaluated together because they cannot be separated: a condition token is only informative in a model trained on several health conditions, whereas in a per-class model the condition is constant and the token would not distinguish between images.

\begin{table}[pos=!htbp]
\centering
\caption{Design factors of the diffusion fine-tuning strategies compared in Experiment~1.}
\label{tab:ablationFactors}
\begin{tabular}{lcccc}
\toprule
Method & Models per fold & Prior preservation & Shared \& instance tokens & Condition token \\
\midrule
$\text{DB}$ & 3 (one per class) & \checkmark & -- & -- \\
$\text{DB}^\text{2T}$ & 3 (one per class) & -- & \checkmark & -- \\
$\text{DB}^\text{3T}$ & 1 (joint) & -- & \checkmark & \checkmark \\
\bottomrule
\end{tabular}
\end{table}

For each method, we evaluate synthetic data both as a replacement for and as a complement to real training images. In the first scenario, the classifier is trained exclusively on a synthetic dataset containing the same number of samples as the corresponding real training partition. In the second, the complete real training partition is supplemented with synthetic images in proportions ranging from 25\% to 200\% of the number of real training samples, in 25\% increments. This analysis examines how classification performance changes with the amount of synthetic data and whether increasing that amount leads to saturation or diminishing returns.

\vspace{6pt}
\noindent\textbf{Experiment 2: Comparison with data augmentation baselines.}
This experiment compares the proposed $\text{DB}^\text{3T}$ with non-generative and generative data augmentation methods. The reference classifier training pipeline, described in Section~\ref{sec:evaluation_protocol}, combines basic geometric and photometric augmentations with dynamic HM. Three non-generative variants are considered: TrivialAugment replaces the basic transformations while retaining dynamic HM, whereas CutMix and MixUp add sample mixing to the reference pipeline.

For generative augmentation, Self-Attention CycleGAN (Sa-CyGAN) is included as an adversarial image-to-image translation method previously applied to agricultural data augmentation for disease classification~\cite{Liu2024}. DataDream~\cite{kim2024DataDreamFGDG} is included as an existing diffusion-based dataset generation method that, like $\text{DB}^\text{3T}$, adapts a pretrained diffusion model with LoRA and can learn all classes within a single model, but conditions generation on the class names rather than on learned tokens. Sa-CyGAN, DataDream, and $\text{DB}^\text{3T}$ supplement the real training partition with synthetic images using a common real-to-synthetic ratio selected from the proportion analysis conducted in Experiment~1.

\vspace{6pt}
\noindent\textbf{Experiment 3: Cross-architecture validation.}
This experiment assesses whether the findings of Experiments~1 and~2 remain consistent when the convolutional classifier is replaced with a transformer-based classifier~\cite{dosovitskiy2021ImageW1WTIRS}. Both analyses are repeated using the same cross-validation partitions, preprocessing procedure, augmentation configurations, synthetic-data proportions, and input resolutions, allowing us to examine the consistency of the results across the two classifier architectures.

\subsection{Implementation Details}
\label{sec:implDetails}

\noindent\textbf{Data augmentation.}
Basic geometric and photometric augmentations are implemented using FastAI~\cite{howard2020FastaiLADL}. Geometric transformations include horizontal flipping with probability $p=0.5$, random rotation up to $\pm10$\textdegree, random zoom between $1.0$ and $1.1\times$, and perspective warping with magnitude $0.2$. Rotation, zoom, and warping use an application probability of $p_{\text{affine}}=0.75$, with reflection padding used to fill empty regions. Brightness and contrast adjustments use \texttt{max\_lighting}$=0.2$ and an application probability of $p_{\text{lighting}}=0.75$. Dynamic HM follows the procedure described in~\cite{pascual2026EvaluatingHM} and is applied during classifier training with probability $p_{\mathrm{HM}}=\mathrm{0.5}$. TrivialAugment is implemented using the TrivialAugmentWide implementation provided by torchvision, with its default settings. For sample-mixing strategies, MixUp and CutMix use $\alpha=0.4$ and $\alpha=1.0$, respectively.

\vspace{6pt}
\noindent\textbf{Adversarial training and generation.}
Sa-CyGAN follows the SM-CycleGAN framework~\cite{Liu2024}. Separate models are trained for bidirectional translation between healthy leaves and each symptomatic class: spider mite and downy mildew. Input images undergo the HM preprocessing described in Section~\ref{sec:evaluation_protocol}, and basic geometric and photometric augmentations are applied during training. The generators use an encoder–bottleneck–decoder architecture with nine residual blocks. The discriminators use a PatchGAN-style architecture with self-attention modules inserted before the final high-dimensional block and the output layer.

Training uses a least-squares adversarial loss and an $L_1$ cycle-consistency loss with weight $\lambda_{\mathrm{cycle}}=10$. The discriminator is updated five times per generator update. Both networks are optimized using Adam with a learning rate of $10^{-4}$ and a batch size of 16 for 5,000 steps. Training and image generation are performed at a resolution of $256 \times 256$ pixels, following the resolution used in the original SM-CycleGAN framework~\cite{Liu2024}.

\vspace{6pt}
\noindent\textbf{DataDream.}
The original DataDream implementation~\cite{kim2024DataDreamFGDG}, based on Stable Diffusion 2.1, is updated to Stable Diffusion 3.5 Medium~\cite{stabilityai2024StableD3M} so that it shares the base model with the proposed method and avoids performance differences attributable to the base model. We use its dataset-level variant, in which a single LoRA adapter is trained jointly on all three health conditions for each fold. This variant achieved the highest average performance in the original study, and its authors found it beneficial when all classes share a common appearance and differ only in subtle details, as is the case for grapevine leaves under different health conditions. Following the original method, LoRA is applied to both the denoising network and the text encoders, specifically to the attention layers of the denoiser and of the CLIP-L and OpenCLIP-G encoders, while T5-XXL remains frozen, and no prior-preservation loss is used. Each training image is paired with a class-name prompt following the DataDream template: ``a leaf photo of a healthy grapevine leaf'', ``a leaf photo of a grapevine leaf with downy mildew'', and ``a leaf photo of a grapevine leaf with spider mite damage''. The same prompts are used for generation. Fine-tuning follows the hyperparameters of the original implementation, using LoRA rank $r=16$ with $\alpha=16$, a batch size of 8, and the AdamW optimizer with a learning rate of $10^{-4}$, weight decay of 0.01, and a cosine schedule with 100 warm-up steps. Training runs for 10,000 steps at $512 \times 512$ pixels. Synthetic images are generated at $512 \times 512$ pixels with 50 inference steps and a classifier-free guidance scale of 2.0, following the original generation settings.

\vspace{6pt}
\noindent\textbf{Diffusion fine-tuning and generation.}
All three DreamBooth-based methods ($\text{DB}$, $\text{DB}^{\text{2T}}$, and $\text{DB}^{\text{3T}}$) use Stable Diffusion 3.5 Medium~\cite{stabilityai2024StableD3M} and share the same optimization hyperparameters. LoRA is applied only to the denoising network, with rank $r=32$ and scaling parameter $\alpha=16$, while the CLIP-L, OpenCLIP-G, and T5-XXL text encoders remain frozen. Fine-tuning is performed at $512 \times 512$ pixels for 10,000 steps, using a batch size of 4 and the 8-bit AdamW optimizer with a learning rate of $10^{-4}$, weight decay of 0.01, and a cosine learning-rate schedule without warm-up. All runs use mixed bfloat16 precision and a fixed training seed of 42.

Synthetic images are generated at $512 \times 512$ pixels using the \texttt{euler\_a} sampler with 30 inference steps and a classifier-free guidance scale of 7.5. This resolution was chosen to remain consistent with the high-resolution operating regime of the pretrained Stable Diffusion 3.5 Medium model, rather than reducing generation to the $256 \times 256$ resolution used by Sa-CyGAN.

\vspace{6pt}
\noindent\textbf{Token selection and method-specific settings.}
Following the rare-identifier selection rationale of DreamBooth~\cite{ruiz2023DreamBoothFTTDMSG}, we construct a candidate list adapted to the text encoders used by Stable Diffusion 3.5 Medium. Candidates are short alphanumeric strings that map to a single token under each tokenizer associated with CLIP-L, OpenCLIP-G, and T5-XXL, allowing the same textual identifier to be used across all three encoders. For each tokenizer, token IDs are normalized by the corresponding vocabulary size, and the resulting relative vocabulary positions are combined to rank the candidates, prioritizing identifiers located later in the vocabularies as a heuristic for rarity. Both multi-token methods select identifiers sequentially and without replacement from this ranked list. For $\text{DB}^{\text{2T}}$, the shared identifier is selected first, followed by the instance-specific identifiers. For $\text{DB}^{\text{3T}}$, identifiers are assigned in hierarchical order: first the shared grapevine identifier, then the condition-specific identifiers, and finally the instance-specific identifiers. In $\text{DB}^{\text{2T}}$, this sequential rare-token assignment replaces the original clustering-based assignment, which is not directly applicable to the distinct embedding spaces of the three text encoders used by Stable Diffusion 3.5 Medium.

For each cross-validation fold, $\text{DB}$ and $\text{DB}^{\text{2T}}$ are fine-tuned independently for each health condition, whereas $\text{DB}^{\text{3T}}$ is fine-tuned jointly on all three classes. Standard $\text{DB}$ uses a prior-preservation dataset generated by the base Stable Diffusion 3.5 Medium model with the prompt ``a picture of a leaf''. Its size matches the number of real training images. Both multi-token methods omit prior-preservation regularization. For all generative methods, synthetic samples are allocated across health conditions in proportion to the class distribution of the corresponding real training partition.

\vspace{6pt}
\noindent\textbf{Classifier training.}
Experiments~1 and~2 use ResNet-18, while Experiment~3 uses ViT-Tiny (\texttt{vit\_tiny\_patch16\_224}). Both models are initialized with ImageNet-pretrained weights. All real and synthetic images are resized to the classifier input resolution evaluated in each experiment: $128 \times 128$, $256 \times 256$, or $512 \times 512$ pixels. For ViT-Tiny, the \texttt{augreg\_in21k\_ft\_in1k} checkpoint provided by timm~\cite{wightman2019PyTorchIM} is used, and the positional embeddings of the pretrained model are interpolated bicubically to match the patch grid associated with each input resolution. Both classifiers are trained using cross-entropy loss, a batch size of 64, and the Adam optimizer following fastai's fine-tuning procedure: the pretrained backbone is first frozen for one epoch with a learning rate of $10^{-3}$, after which the complete network is trained with the OneCycle schedule, using a maximum learning rate of $5 \times 10^{-4}$ for the classification head and discriminative learning rates for the backbone. The unfrozen stage lasts 20 epochs for ResNet-18 and 50 epochs for ViT-Tiny. The checkpoint with the lowest loss on the validation subset is used for evaluation.

\vspace{6pt}
\noindent\textbf{Hardware setup.}
All experiments are conducted on a workstation running Ubuntu 24.04, equipped with an NVIDIA RTX 6000 Ada Generation GPU with 48 GB of VRAM, two AMD EPYC 9334 32-core processors, and 64 GB of RAM.

\section{Results}
\label{sec:results}

This section presents the results of the three experiments described in Section~\ref{sec:experimentalDes}. First, we compare the diffusion fine-tuning methods and analyze the effect of the synthetic-data proportion (Section~\ref{sec:exp1Res}). Next, we compare the selected $\text{DB}^\text{3T}$ configuration with representative non-generative and generative augmentation baselines (Section~\ref{sec:exp2Res}). Finally, we repeat both analyses using a Vision Transformer to assess whether the observed performance trends remain consistent across classifier architectures (Section~\ref{sec:exp3Res}).

\begin{figure}[pos=!htbp]
    \centering
    \newcommand{\synthimg}[1]{\IfFileExists{#1}{\includegraphics[width=1.2in,height=1.2in]{#1}}{\fbox{\parbox[c][1.1in][c]{1.1in}{\centering\small Missing\\image}}}}
    \resizebox{0.95\linewidth}{!}{%
    \begin{tikzpicture}[picture format/.style={inner sep=0.1pt,}]
        \node[picture format] (H_CyGAN) {\synthimg{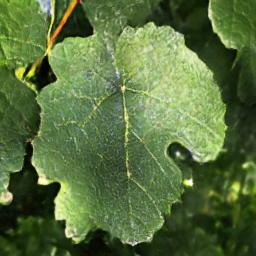}};
        \node[picture format,anchor=west, xshift=0.3cm] (H_DD) at (H_CyGAN.east) {\synthimg{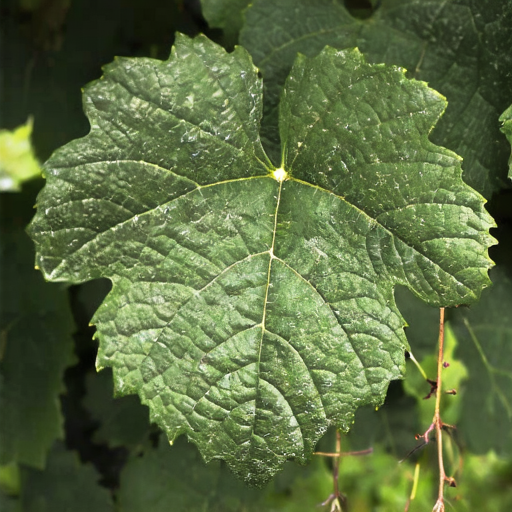}};
        \node[picture format,anchor=west, xshift=0.3cm] (H_DB) at (H_DD.east) {\synthimg{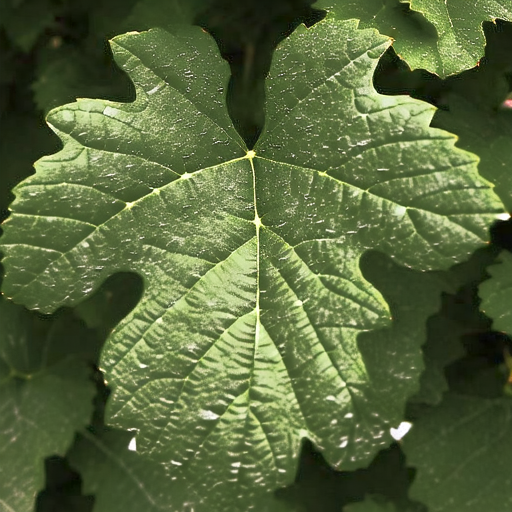}};
        \node[picture format,anchor=west, xshift=0.3cm] (H_DB2) at (H_DB.east) {\synthimg{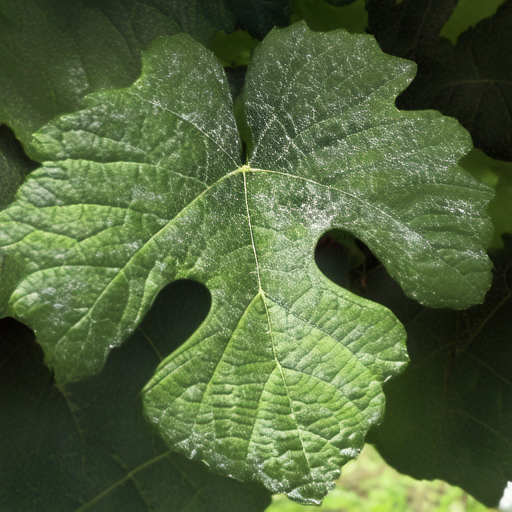}};
        \node[picture format,anchor=west, xshift=0.3cm] (H_Diff) at (H_DB2.east) {\synthimg{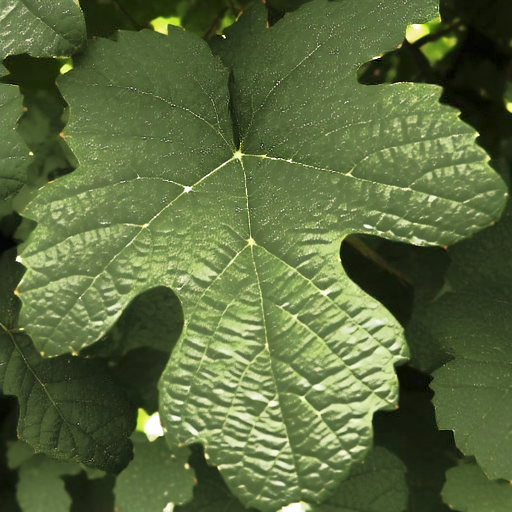}};
        \node[picture format,anchor=north, yshift=-0.3cm] (M_CyGAN) at (H_CyGAN.south) {\synthimg{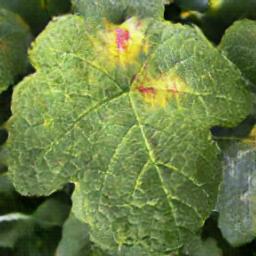}};
        \node[picture format,anchor=west, xshift=0.3cm] (M_DD) at (M_CyGAN.east) {\synthimg{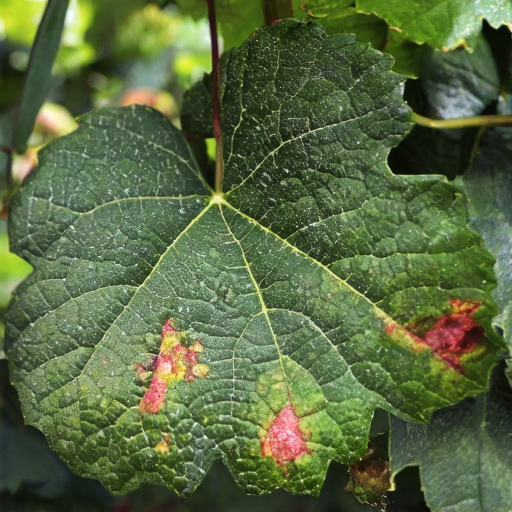}};
        \node[picture format,anchor=west, xshift=0.3cm] (M_DB) at (M_DD.east) {\synthimg{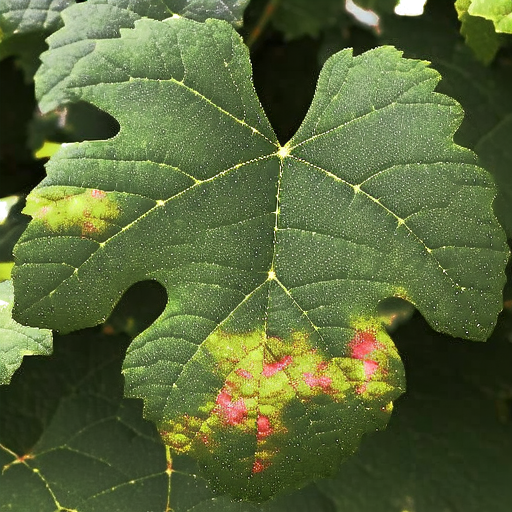}};
        \node[picture format,anchor=west, xshift=0.3cm] (M_DB2) at (M_DB.east) {\synthimg{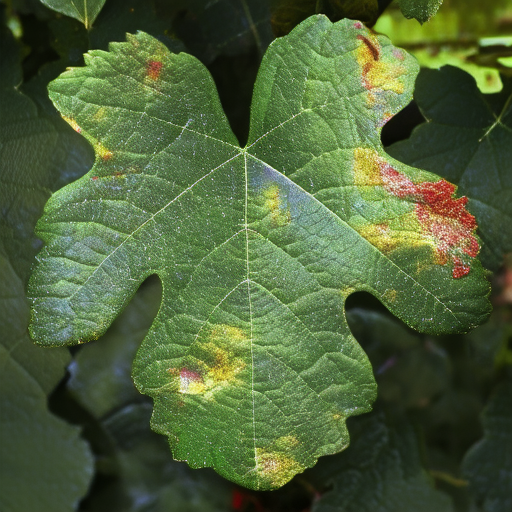}};
        \node[picture format,anchor=west, xshift=0.3cm] (M_Diff) at (M_DB2.east) {\synthimg{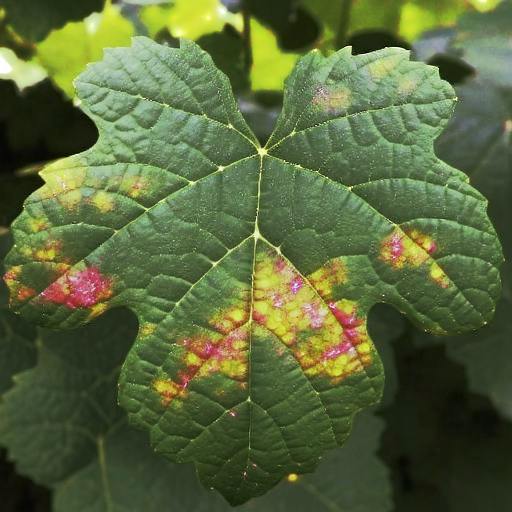}};
        \node[picture format,anchor=north, yshift=-0.3cm] (S_CyGAN) at (M_CyGAN.south) {\synthimg{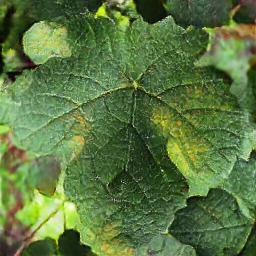}};
        \node[picture format,anchor=west, xshift=0.3cm] (S_DD) at (S_CyGAN.east) {\synthimg{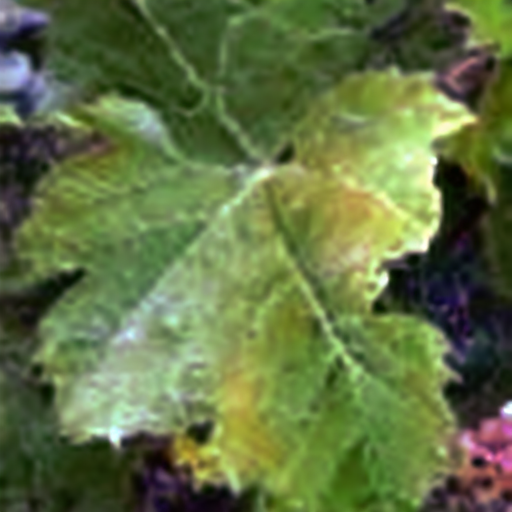}};
        \node[picture format,anchor=west, xshift=0.3cm] (S_DB) at (S_DD.east) {\synthimg{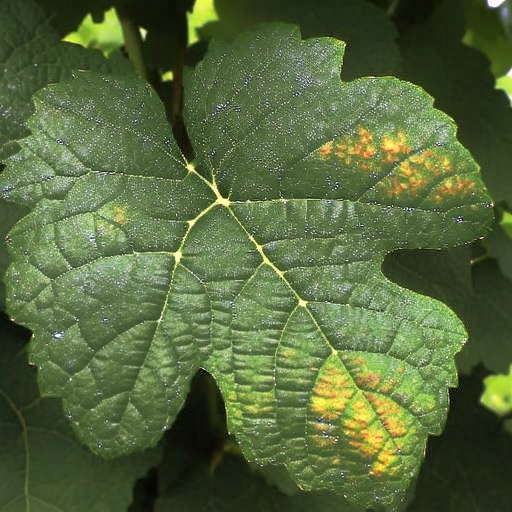}};
        \node[picture format,anchor=west, xshift=0.3cm] (S_DB2) at (S_DB.east) {\synthimg{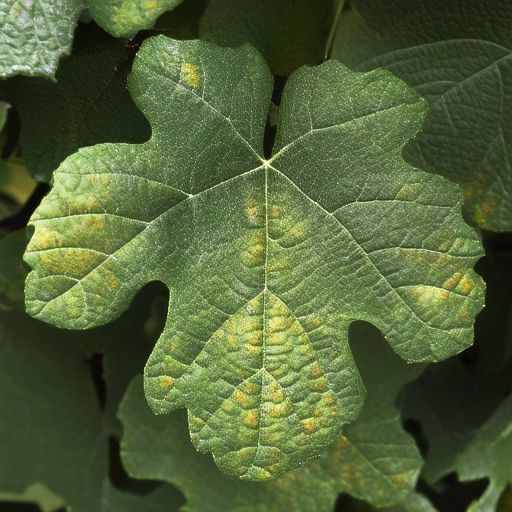}};
        \node[picture format,anchor=west, xshift=0.3cm] (S_Diff) at (S_DB2.east) {\synthimg{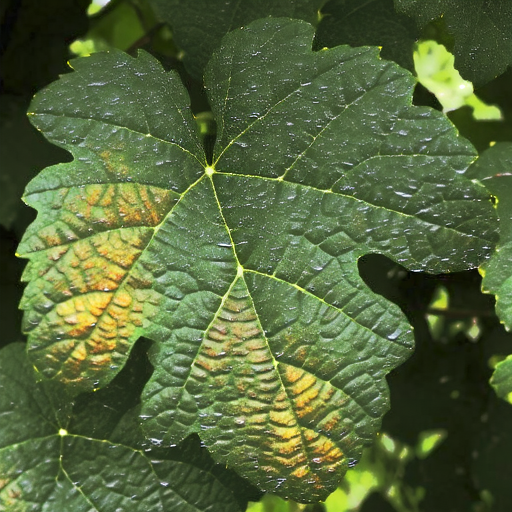}};
        \node[anchor=base, yshift=0.3cm] at (H_CyGAN.north) {\Large Sa-CyGAN};
        \node[anchor=base, yshift=0.3cm] at (H_DD.north) {\Large DataDream};
        \node[anchor=base, yshift=0.3cm] at (H_DB.north) {\Large DB};
        \node[anchor=base, yshift=0.3cm] at (H_DB2.north) {\Large DB$^{\text{2T}}$};
        \node[anchor=base, yshift=0.3cm] at (H_Diff.north) {\Large DB$^{\text{3T}}$};
        \node[anchor=east, xshift=-0.2cm] at (H_CyGAN.west) {\parbox[t]{0.6in}{\centering \Large Healthy}};
        \node[anchor=east, xshift=-0.2cm] at (M_CyGAN.west) {\parbox[t]{0.6in}{\centering \Large Downy mildew}};
        \node[anchor=east, xshift=-0.2cm] at (S_CyGAN.west) {\parbox[t]{0.6in}{\centering \Large Spider mite}};
    \end{tikzpicture}%
    }
    \caption{Representative synthetic images generated for the three health conditions. Columns correspond to Self-Attention CycleGAN (Sa-CyGAN), DataDream, standard single-token DreamBooth ($\text{DB}$), the two-level multi-token ($\text{DB}^{\text{2T}}$), and the proposed three-level token-conditioning ($\text{DB}^{\text{3T}}$). Rows correspond to healthy, downy mildew, and spider mite samples.}
    \label{fig:synthetic_samples}
\end{figure}

Before presenting the quantitative results, Figure~\ref{fig:synthetic_samples} shows representative synthetic images generated by each method for the three health conditions. The figure provides a qualitative comparison between the image-to-image Sa-CyGAN approach and the diffusion-based configurations (DataDream, $\text{DB}$, $\text{DB}^\text{2T}$, and $\text{DB}^\text{3T}$). An extended gallery containing additional samples from all methods and health conditions is provided in Appendix~\ref{sec:appendix_gallery}.

\subsection{Experiment 1: Token-Conditioning and Synthetic-Data Proportion Analysis}
\label{sec:exp1Res}

Table~\ref{tab:exp1Results} details the balanced accuracy of classifiers trained using synthetic images generated by the three DreamBooth-based methods, evaluated across all input resolutions and synthetic-data proportions.

\begin{table}[pos=!htbp]
\centering
\caption{Balanced accuracy obtained with ResNet-18 for the three DreamBooth-based methods across input resolutions and synthetic-data proportions. Real and synthetic data percentages are expressed relative to the size of the corresponding real training partition. Results are reported as mean $\pm$ standard deviation over 25 runs (5 folds $\times$ 5 repetitions). The highest mean at each input resolution is highlighted in \textbf{bold}.}
\label{tab:exp1Results}
    \begin{tabular}{rrrrrr}
        \toprule
        Input Size & Real (\%) & Synthetic (\%) & $\text{DB}$ & $\text{DB}^{\text{2T}}$ & $\text{DB}^{\text{3T}}$ \\
        \midrule
        $128 \times 128$ & $0$ & $100$ & $0.6643 {\scriptscriptstyle \pm 0.0369}$ & $0.6879 {\scriptscriptstyle \pm 0.0469}$ & $0.6863 {\scriptscriptstyle \pm 0.0616}$ \\
         & $100$ & 0 & $0.8525 {\scriptscriptstyle \pm 0.0312}$ & $0.8525 {\scriptscriptstyle \pm 0.0312}$ & $0.8525 {\scriptscriptstyle \pm 0.0312}$ \\
         &  & $25$ & $0.8579 {\scriptscriptstyle \pm 0.0254}$ & $0.8574 {\scriptscriptstyle \pm 0.0310}$ & $0.8526 {\scriptscriptstyle \pm 0.0280}$ \\
         &  & $50$ & $0.8521 {\scriptscriptstyle \pm 0.0334}$ & $0.8599 {\scriptscriptstyle \pm 0.0231}$ & $0.8580 {\scriptscriptstyle \pm 0.0361}$ \\
         &  & $75$ & $0.8632 {\scriptscriptstyle \pm 0.0323}$ & $0.8566 {\scriptscriptstyle \pm 0.0270}$ & $0.8684 {\scriptscriptstyle \pm 0.0296}$ \\
         &  & $100$ & $0.8589 {\scriptscriptstyle \pm 0.0291}$ & $0.8541 {\scriptscriptstyle \pm 0.0275}$ & $0.8725 {\scriptscriptstyle \pm 0.0209}$ \\
         &  & $125$ & $0.8599 {\scriptscriptstyle \pm 0.0307}$ & $0.8600 {\scriptscriptstyle \pm 0.0242}$ & $0.8761 {\scriptscriptstyle \pm 0.0277}$ \\
         &  & $150$ & $0.8637 {\scriptscriptstyle \pm 0.0260}$ & $0.8609 {\scriptscriptstyle \pm 0.0234}$ & $0.8621 {\scriptscriptstyle \pm 0.0322}$ \\
         &  & $175$ & $0.8609 {\scriptscriptstyle \pm 0.0308}$ & $0.8635 {\scriptscriptstyle \pm 0.0246}$ & $\pmb{0.8783 {\scriptscriptstyle \pm 0.0266}}$ \\
         &  & $200$ & $0.8708 {\scriptscriptstyle \pm 0.0265}$ & $0.8648 {\scriptscriptstyle \pm 0.0198}$ & $0.8656 {\scriptscriptstyle \pm 0.0275}$ \\
        \midrule
        $256 \times 256$ & $0$ & $100$ & $0.6981 {\scriptscriptstyle \pm 0.0664}$ & $0.6864 {\scriptscriptstyle \pm 0.0585}$ & $0.6932 {\scriptscriptstyle \pm 0.0815}$ \\
         & $100$ & 0 & $0.8903 {\scriptscriptstyle \pm 0.0256}$ & $0.8903 {\scriptscriptstyle \pm 0.0256}$ & $0.8903 {\scriptscriptstyle \pm 0.0256}$ \\
         &  & $25$ & $0.8943 {\scriptscriptstyle \pm 0.0247}$ & $0.8928 {\scriptscriptstyle \pm 0.0276}$ & $0.9023 {\scriptscriptstyle \pm 0.0255}$ \\
         &  & $50$ & $0.8985 {\scriptscriptstyle \pm 0.0229}$ & $0.8990 {\scriptscriptstyle \pm 0.0262}$ & $0.9010 {\scriptscriptstyle \pm 0.0277}$ \\
         &  & $75$ & $0.9045 {\scriptscriptstyle \pm 0.0242}$ & $0.9002 {\scriptscriptstyle \pm 0.0260}$ & $0.9099 {\scriptscriptstyle \pm 0.0320}$ \\
         &  & $100$ & $0.9020 {\scriptscriptstyle \pm 0.0268}$ & $0.9005 {\scriptscriptstyle \pm 0.0235}$ & $\pmb{0.9166 {\scriptscriptstyle \pm 0.0241}}$ \\
         &  & $125$ & $0.8970 {\scriptscriptstyle \pm 0.0239}$ & $0.9024 {\scriptscriptstyle \pm 0.0218}$ & $0.8984 {\scriptscriptstyle \pm 0.0276}$ \\
         &  & $150$ & $0.9056 {\scriptscriptstyle \pm 0.0235}$ & $0.9077 {\scriptscriptstyle \pm 0.0242}$ & $0.9015 {\scriptscriptstyle \pm 0.0242}$ \\
         &  & $175$ & $0.9059 {\scriptscriptstyle \pm 0.0218}$ & $0.9096 {\scriptscriptstyle \pm 0.0229}$ & $0.9092 {\scriptscriptstyle \pm 0.0238}$ \\
         &  & $200$ & $0.9062 {\scriptscriptstyle \pm 0.0268}$ & $0.9018 {\scriptscriptstyle \pm 0.0242}$ & $0.9092 {\scriptscriptstyle \pm 0.0253}$ \\
        \midrule
        $512 \times 512$ & $0$ & $100$ & $0.6018 {\scriptscriptstyle \pm 0.0601}$ & $0.6374 {\scriptscriptstyle \pm 0.0485}$ & $0.6672 {\scriptscriptstyle \pm 0.0379}$ \\
         & $100$ & $0$ & $0.8969 {\scriptscriptstyle \pm 0.0262}$ & $0.8969 {\scriptscriptstyle \pm 0.0262}$ & $0.8969 {\scriptscriptstyle \pm 0.0262}$ \\
         &  & $25$ & $0.9072 {\scriptscriptstyle \pm 0.0237}$ & $0.9108 {\scriptscriptstyle \pm 0.0192}$ & $0.9189 {\scriptscriptstyle \pm 0.0271}$ \\
         &  & $50$ & $0.9204 {\scriptscriptstyle \pm 0.0167}$ & $0.9057 {\scriptscriptstyle \pm 0.0145}$ & $0.9273 {\scriptscriptstyle \pm 0.0237}$ \\
         &  & $75$ & $0.9139 {\scriptscriptstyle \pm 0.0212}$ & $0.9109 {\scriptscriptstyle \pm 0.0217}$ & $0.9172 {\scriptscriptstyle \pm 0.0229}$ \\
         &  & $100$ & $0.9200 {\scriptscriptstyle \pm 0.0182}$ & $0.9153 {\scriptscriptstyle \pm 0.0180}$ & $\pmb{0.9311 {\scriptscriptstyle \pm 0.0183}}$ \\
         &  & $125$ & $0.9228 {\scriptscriptstyle \pm 0.0237}$ & $0.9150 {\scriptscriptstyle \pm 0.0211}$ & $0.9132 {\scriptscriptstyle \pm 0.0228}$ \\
         &  & $150$ & $0.9258 {\scriptscriptstyle \pm 0.0271}$ & $0.9134 {\scriptscriptstyle \pm 0.0219}$ & $0.9222 {\scriptscriptstyle \pm 0.0231}$ \\
         &  & $175$ & $0.9228 {\scriptscriptstyle \pm 0.0232}$ & $0.9194 {\scriptscriptstyle \pm 0.0207}$ & $0.9234 {\scriptscriptstyle \pm 0.0222}$ \\
         &  & $200$ & $0.9234 {\scriptscriptstyle \pm 0.0192}$ & $0.9152 {\scriptscriptstyle \pm 0.0213}$ & $0.9189 {\scriptscriptstyle \pm 0.0245}$ \\
        \bottomrule
        \end{tabular}
\end{table}

In the exclusively synthetic training scenario (0\% real, 100\% synthetic), all configurations yield substantially lower performance than the real-only baseline (100\% real, 0\% synthetic). When synthetic images are combined with the full real training set (100\% real + varying synthetic proportions), all three configurations improve upon the real-only baseline at nearly all evaluated proportions and resolutions, the only exception being $\text{DB}$ with 50\% synthetic data at $128 \times 128$.

The two-level method ($\text{DB}^{\text{2T}}$) shows no consistent advantage over single-token DreamBooth ($\text{DB}$).  In contrast, the proposed three-level method ($\text{DB}^{\text{3T}}$) achieves the highest peak balanced accuracy at every resolution: $0.8783$ at $128 \times 128$ using 175\% synthetic data, $0.9166$ at $256 \times 256$ using 100\%, and an overall maximum of $0.9311$ at $512 \times 512$ using 100\%. Performance does not increase monotonically with the synthetic-data proportion. For $\text{DB}^{\text{3T}}$, proportions above 100\% yield no further improvement at $256 \times 256$ or $512 \times 512$, whereas the highest mean at $128 \times 128$ is obtained with 175\%. The advantage of $\text{DB}^{\text{3T}}$ is not limited to its peak values: averaged over the eight mixed proportions, it obtains the highest mean balanced accuracy at every resolution ($0.8667$, $0.9060$, and $0.9215$, compared with at most $0.8609$, $0.9018$, and $0.9195$ for the other two methods), and it achieves the highest mean among the three methods in 14 of the 24 combinations of resolution and proportion. Accordingly, $\text{DB}^{\text{3T}}$ is carried forward to Experiment~2.%

\subsection{Experiment 2: Comparison with Data Augmentation Baselines}
\label{sec:exp2Res}

Table~\ref{tab:exp2res} presents the balanced accuracy obtained by the non-generative augmentation configurations and the generative methods. Based on the synthetic-data proportion analysis conducted in Experiment~1, Sa-CyGAN, DataDream, and $\text{DB}^{\text{3T}}$ are evaluated using a fixed 1:1 real-to-synthetic data ratio (100\% real data combined with 100\% synthetic data). This proportion yielded the highest performance for $\text{DB}^{\text{3T}}$ at $256 \times 256$ and $512 \times 512$ pixels, while remaining close to its best result at $128 \times 128$.

\begin{table}[pos=!htbp]
\centering
\caption{Balanced accuracy results obtained with ResNet-18 for the reference training pipeline and the evaluated non-generative and generative augmentation methods. Sa-CyGAN, DataDream, and $\text{DB}^{\text{3T}}$ use a fixed 1:1 real-to-synthetic data ratio. Results are reported as mean $\pm$ standard deviation over 25 runs (5 folds $\times$ 5 repetitions). The highest mean at each input resolution is highlighted in \textbf{bold}.}
\begin{tabular}{lrrr}
\toprule
 & \multicolumn{3}{c}{Input Size} \\
\cmidrule(lr){2-4}
Method & $128 \times 128$ & $256 \times 256$ & $512 \times 512$ \\
\midrule
Basic augmentation + HM & $0.8525 {\scriptscriptstyle \pm 0.0312}$ & $0.8903 {\scriptscriptstyle \pm 0.0256}$ & $0.8969 {\scriptscriptstyle \pm 0.0262}$ \\
TrivialAugment & $0.8440 {\scriptscriptstyle \pm 0.0239}$ & $0.8867 {\scriptscriptstyle \pm 0.0288}$ & $0.9012 {\scriptscriptstyle \pm 0.0223}$ \\
CutMix & $0.7670 {\scriptscriptstyle \pm 0.0443}$ & $0.8167 {\scriptscriptstyle \pm 0.0283}$ & $0.8303 {\scriptscriptstyle \pm 0.0397}$ \\
MixUp & $0.8265 {\scriptscriptstyle \pm 0.0339}$ & $0.8578 {\scriptscriptstyle \pm 0.0202}$ & $0.8737 {\scriptscriptstyle \pm 0.0245}$ \\
Sa-CyGAN & $0.8535 {\scriptscriptstyle \pm 0.0221}$ & $0.8919 {\scriptscriptstyle \pm 0.0138}$ & $0.9158 {\scriptscriptstyle \pm 0.0237}$ \\
DataDream & $0.8687 {\scriptscriptstyle \pm 0.0304}$ & $0.9001 {\scriptscriptstyle \pm 0.0238}$ & $0.9069 {\scriptscriptstyle \pm 0.0216}$ \\
$\text{DB}^{\text{3T}}$ & $\pmb{0.8725 {\scriptscriptstyle \pm 0.0209}}$ & $\pmb{0.9166 {\scriptscriptstyle \pm 0.0241}}$ & $\pmb{0.9311 {\scriptscriptstyle \pm 0.0183}}$ \\
\bottomrule
\end{tabular}
\label{tab:exp2res}
\end{table}

Among the non-generative configurations, the reference pipeline combining basic augmentations with dynamic HM achieves the strongest overall performance  at $128 \times 128$ and $256 \times 256$. Replacing the basic transformations with TrivialAugment yields slightly lower balanced accuracy at these two resolutions and a slightly higher value at $512 \times 512$ ($0.9012$ compared with $0.8969$). The incorporation of sample-mixing strategies also reduces performance relative to the reference pipeline. CutMix causes the largest decrease, reaching $0.7670$ at $128 \times 128$, while MixUp performs better than CutMix but does not surpass the reference pipeline at any resolution.

Adding synthetic images generated by Sa-CyGAN produces modest improvements over the reference pipeline. At the highest resolution ($512 \times 512$), Sa-CyGAN achieves a balanced accuracy of $0.9158$, compared with $0.8969$ for the reference pipeline, whereas its improvements at $128 \times 128$ and $256 \times 256$ are below 0.002. In contrast, both diffusion-based methods improve upon the reference pipeline at every resolution. DataDream yields gains of $0.0162$, $0.0098$, and $0.0100$ at $128 \times 128$, $256 \times 256$, and $512 \times 512$, respectively, while the proposed three-level token-conditioning configuration ($\text{DB}^{\text{3T}}$) yields larger gains and achieves the highest balanced accuracy among all evaluated methods at every resolution: $0.8725$ at $128 \times 128$ ($+0.0200$), $0.9166$ at $256 \times 256$ ($+0.0263$), and $0.9311$ at $512 \times 512$ ($+0.0342$).

\subsection{Experiment 3: Cross-Architecture Validation}
\label{sec:exp3Res}

Table~\ref{tab:vit_exp1} presents the balanced accuracy obtained with the Vision Transformer across input resolutions and synthetic-data proportions for the three DreamBooth-based methods: standard single-token DreamBooth ($\text{DB}$), the two-level multi-token ($\text{DB}^{\text{2T}}$), and the proposed three-level token-conditioning ($\text{DB}^{\text{3T}}$).

\begin{table}[pos=!htbp]
\centering
\caption{Balanced accuracy results obtained with ViT-Tiny for the three DreamBooth-based methods across input resolutions and synthetic-data proportions. Real and synthetic data percentages are expressed relative to the size of the corresponding real training partition.  Results are reported as mean $\pm$ standard deviation over 25 runs (5 folds $\times$ 5 repetitions). The highest mean at each input resolution is highlighted in \textbf{bold}.}
\label{tab:vit_exp1}
    \begin{tabular}{rrrrrr}
    \toprule
    Input Size & Real (\%) & Synthetic (\%) & $\text{DB}$ & $\text{DB}^{\text{2T}}$ & $\text{DB}^{\text{3T}}$ \\ \midrule
    $128 \times 128$ & $0$ & $100$ & $0.7849 {\scriptscriptstyle \pm 0.0300}$ & $0.7889 {\scriptscriptstyle \pm 0.0139}$ & $0.7843 {\scriptscriptstyle \pm 0.0160}$ \\
     & $100$ & $0$ & $0.8997 {\scriptscriptstyle \pm 0.0327}$ & $0.8997 {\scriptscriptstyle \pm 0.0327}$ & $0.8997 {\scriptscriptstyle \pm 0.0327}$ \\
     &  & $25$ & $0.9023 {\scriptscriptstyle \pm 0.0243}$ & $0.9052 {\scriptscriptstyle \pm 0.0258}$ & $0.8997 {\scriptscriptstyle \pm 0.0254}$ \\
     &  & $50$ & $0.9023 {\scriptscriptstyle \pm 0.0287}$ & $0.8967 {\scriptscriptstyle \pm 0.0223}$ & $0.9058 {\scriptscriptstyle \pm 0.0251}$ \\
     &  & $75$ & $0.9031 {\scriptscriptstyle \pm 0.0235}$ & $0.9054 {\scriptscriptstyle \pm 0.0349}$ & $0.9054 {\scriptscriptstyle \pm 0.0214}$ \\
     &  & $100$ & $0.9038 {\scriptscriptstyle \pm 0.0284}$ & $0.9066 {\scriptscriptstyle \pm 0.0101}$ & $\pmb{0.9104 {\scriptscriptstyle \pm 0.0224}}$ \\
     &  & $125$ & $0.8835 {\scriptscriptstyle \pm 0.0172}$ & $0.8901 {\scriptscriptstyle \pm 0.0187}$ & $0.9069 {\scriptscriptstyle \pm 0.0148}$ \\
     &  & $150$ & $0.8881 {\scriptscriptstyle \pm 0.0252}$ & $0.8908 {\scriptscriptstyle \pm 0.0292}$ & $0.8988 {\scriptscriptstyle \pm 0.0312}$ \\
     &  & $175$ & $0.8925 {\scriptscriptstyle \pm 0.0313}$ & $0.8902 {\scriptscriptstyle \pm 0.0260}$ & $0.8981 {\scriptscriptstyle \pm 0.0252}$ \\
     &  & $200$ & $0.8951 {\scriptscriptstyle \pm 0.0163}$ & $0.8883 {\scriptscriptstyle \pm 0.0333}$ & $0.8926 {\scriptscriptstyle \pm 0.0283}$ \\
    \midrule
    $256 \times 256$ & $0$ & $100$ & $0.7852 {\scriptscriptstyle \pm 0.0402}$ & $0.7730 {\scriptscriptstyle \pm 0.0275}$ & $0.7784 {\scriptscriptstyle \pm 0.0168}$ \\
     & $100$ & $0$ & $0.9320 {\scriptscriptstyle \pm 0.0288}$ & $0.9320 {\scriptscriptstyle \pm 0.0288}$ & $0.9320 {\scriptscriptstyle \pm 0.0288}$ \\
     &  & $25$ & $0.9239 {\scriptscriptstyle \pm 0.0241}$ & $0.9286 {\scriptscriptstyle \pm 0.0238}$ & $0.9320 {\scriptscriptstyle \pm 0.0170}$ \\
     &  & $50$ & $0.9281 {\scriptscriptstyle \pm 0.0178}$ & $0.9246 {\scriptscriptstyle \pm 0.0140}$ & $0.9311 {\scriptscriptstyle \pm 0.0270}$ \\
     &  & $75$ & $0.9318 {\scriptscriptstyle \pm 0.0236}$ & $0.9294 {\scriptscriptstyle \pm 0.0264}$ & $0.9323 {\scriptscriptstyle \pm 0.0166}$ \\
     &  & $100$ & $0.9282 {\scriptscriptstyle \pm 0.0255}$ & $0.9251 {\scriptscriptstyle \pm 0.0194}$ & $\pmb{0.9412 {\scriptscriptstyle \pm 0.0135}}$ \\
     &  & $125$ & $0.9264 {\scriptscriptstyle \pm 0.0204}$ & $0.9171 {\scriptscriptstyle \pm 0.0228}$ & $0.9286 {\scriptscriptstyle \pm 0.0090}$ \\
     &  & $150$ & $0.9193 {\scriptscriptstyle \pm 0.0343}$ & $0.9218 {\scriptscriptstyle \pm 0.0200}$ & $0.9320 {\scriptscriptstyle \pm 0.0160}$ \\
     &  & $175$ & $0.9156 {\scriptscriptstyle \pm 0.0321}$ & $0.9167 {\scriptscriptstyle \pm 0.0241}$ & $0.9300 {\scriptscriptstyle \pm 0.0145}$ \\
     &  & $200$ & $0.9251 {\scriptscriptstyle \pm 0.0227}$ & $0.9186 {\scriptscriptstyle \pm 0.0243}$ & $0.9337 {\scriptscriptstyle \pm 0.0208}$ \\
    \midrule
    $512 \times 512$ & $0$ & $100$ & $0.7338 {\scriptscriptstyle \pm 0.0334}$ & $0.7426 {\scriptscriptstyle \pm 0.0294}$ & $0.7265 {\scriptscriptstyle \pm 0.0370}$ \\
     & $100$ & $0$ & $0.9168 {\scriptscriptstyle \pm 0.0282}$ & $0.9168 {\scriptscriptstyle \pm 0.0282}$ & $0.9168 {\scriptscriptstyle \pm 0.0282}$ \\
     &  & $25$ & $0.9141 {\scriptscriptstyle \pm 0.0224}$ & $0.9171 {\scriptscriptstyle \pm 0.0247}$ & $0.9188 {\scriptscriptstyle \pm 0.0270}$ \\
     &  & $50$ & $0.9145 {\scriptscriptstyle \pm 0.0286}$ & $0.9172 {\scriptscriptstyle \pm 0.0169}$ & $0.9185 {\scriptscriptstyle \pm 0.0268}$ \\
     &  & $75$ & $0.9156 {\scriptscriptstyle \pm 0.0168}$ & $0.9142 {\scriptscriptstyle \pm 0.0196}$ & $0.9232 {\scriptscriptstyle \pm 0.0209}$ \\
     &  & $100$ & $0.9167 {\scriptscriptstyle \pm 0.0215}$ & $0.9192 {\scriptscriptstyle \pm 0.0148}$ & $\pmb{0.9262 {\scriptscriptstyle \pm 0.0132}}$ \\
     &  & $125$ & $0.9111 {\scriptscriptstyle \pm 0.0153}$ & $0.9107 {\scriptscriptstyle \pm 0.0331}$ & $0.9218 {\scriptscriptstyle \pm 0.0194}$ \\
     &  & $150$ & $0.9144 {\scriptscriptstyle \pm 0.0209}$ & $0.9105 {\scriptscriptstyle \pm 0.0211}$ & $0.9189 {\scriptscriptstyle \pm 0.0169}$ \\
     &  & $175$ & $0.9114 {\scriptscriptstyle \pm 0.0217}$ & $0.9052 {\scriptscriptstyle \pm 0.0176}$ & $0.9171 {\scriptscriptstyle \pm 0.0131}$ \\
     &  & $200$ & $0.9116 {\scriptscriptstyle \pm 0.0277}$ & $0.9123 {\scriptscriptstyle \pm 0.0255}$ & $0.9188 {\scriptscriptstyle \pm 0.0142}$ \\
    \bottomrule
    \end{tabular}
\end{table}

As in Experiment~1, training exclusively on synthetic data results in substantially lower performance than the real-only baseline at every input resolution. However, combining real and synthetic images does not consistently improve performance with the Vision Transformer. At $256 \times 256$, neither $\text{DB}$ nor $\text{DB}^{\text{2T}}$ exceeds the real-only baseline at any evaluated synthetic-data proportion. At $512 \times 512$, $\text{DB}$ also remains below the baseline throughout. This contrasts with the ResNet-18 results, where all three methods improve upon the baseline at nearly every evaluated augmentation proportion.

The proposed $\text{DB}^{\text{3T}}$ achieves the highest peak balanced accuracy at each resolution: $0.9104$ at $128 \times 128$, $0.9412$ at $256 \times 256$, and $0.9262$ at $512 \times 512$. All three peaks exceed the corresponding real-only baseline and are obtained with a 1:1 real-to-synthetic ratio. The highest balanced accuracy obtained with the Vision Transformer is $0.9412 \pm 0.0135$ at $256 \times 256$, whereas the highest ResNet-18 result is $0.9311 \pm 0.0183$ at $512 \times 512$. Averaged over the eight mixed proportions, $\text{DB}^{\text{3T}}$ again obtains the highest mean balanced accuracy at every resolution ($0.9022$, $0.9326$, and $0.9204$, compared with at most $0.8967$, $0.9248$, and $0.9137$ for the other two methods) and the highest mean among the three methods in 21 of the 24 combinations of resolution and proportion, and ties for the highest in one more.

Table~\ref{tab:vit_exp2} then compares the non-generative augmentation configurations with Sa-CyGAN, DataDream, and $\text{DB}^{\text{3T}}$ using the Vision Transformer backbone. As in Experiment~2, the generative methods are evaluated using a fixed 1:1 real-to-synthetic data ratio.

\begin{table}[pos=!htbp]
\centering

\caption{Balanced accuracy obtained with ViT-Tiny for the reference training pipeline and the evaluated non-generative and generative augmentation methods. Sa-CyGAN, DataDream, and $\text{DB}^{\text{3T}}$ use a fixed 1:1 real-to-synthetic data ratio. Results are reported as mean $\pm$ standard deviation over 25 runs (5 folds $\times$ 5 repetitions). The highest mean at each input resolution is highlighted in \textbf{bold}.}
\begin{tabular}{lrrr}
\toprule
 & \multicolumn{3}{c}{Input Size} \\
\cmidrule(lr){2-4}
Method & $128 \times 128$ & $256 \times 256$ & $512 \times 512$ \\
\midrule
Basic augmentation + HM & $0.8997 {\scriptscriptstyle \pm 0.0327}$ & $0.9320 {\scriptscriptstyle \pm 0.0288}$ & $0.9168 {\scriptscriptstyle \pm 0.0282}$ \\
TrivialAugment & $0.8989 {\scriptscriptstyle \pm 0.0241}$ & $0.9313 {\scriptscriptstyle \pm 0.0099}$ & $0.9136 {\scriptscriptstyle \pm 0.0097}$ \\
CutMix & $0.8766 {\scriptscriptstyle \pm 0.0324}$ & $0.8949 {\scriptscriptstyle \pm 0.0416}$ & $0.8848 {\scriptscriptstyle \pm 0.0424}$ \\
MixUp & $0.8794 {\scriptscriptstyle \pm 0.0386}$ & $0.8894 {\scriptscriptstyle \pm 0.0474}$ & $0.8909 {\scriptscriptstyle \pm 0.0456}$ \\
Sa-CyGAN & $0.8964 {\scriptscriptstyle \pm 0.0152}$ & $0.9328 {\scriptscriptstyle \pm 0.0172}$ & $0.9151 {\scriptscriptstyle \pm 0.0204}$ \\
DataDream & $0.8959 {\scriptscriptstyle \pm 0.0277}$ & $0.9243 {\scriptscriptstyle \pm 0.0275}$ & $0.9030 {\scriptscriptstyle \pm 0.0418}$ \\
$\text{DB}^{\text{3T}}$ & $\pmb{0.9104 {\scriptscriptstyle \pm 0.0224}}$ & $\pmb{0.9412 {\scriptscriptstyle \pm 0.0135}}$ & $\pmb{0.9262 {\scriptscriptstyle \pm 0.0132}}$ \\
\bottomrule
\end{tabular}
\label{tab:vit_exp2}
\end{table}

Among the non-generative configurations, the reference pipeline combining basic augmentations with dynamic HM achieves the highest balanced accuracy at all three input resolutions. TrivialAugment produces similar but slightly lower results, whereas CutMix and MixUp reduce performance relative to the reference pipeline. Sa-CyGAN remains close to the reference pipeline, producing a small improvement at $256 \times 256$ and slightly lower results at $128 \times 128$ and $512 \times 512$, whereas DataDream obtains lower balanced accuracy than the reference pipeline at all three resolutions. In contrast, the proposed $\text{DB}^{\text{3T}}$ is the only method that improves upon the reference pipeline at every resolution, by $0.0107$, $0.0092$, and $0.0094$ at $128 \times 128$, $256 \times 256$, and $512 \times 512$, respectively, achieving the highest mean balanced accuracy among all evaluated methods. These gains are smaller than the corresponding improvements of $0.0200$, $0.0263$, and $0.0342$ obtained with ResNet-18 using the same 1:1 real-to-synthetic ratio.

\section{Discussion}
\label{sec:discussion}

Across both classifier architectures, training exclusively on synthetic data yields substantially lower performance than the real-only baseline for all evaluated DreamBooth-based methods. This performance gap suggests that the generated images do not fully capture the complexity and natural variability present in field-acquired data. Variations in leaf texture, environmental illumination, background appearance, and symptom progression may be particularly difficult to represent using the available training samples. Together with the improvements obtained when combining real and synthetic images, these findings support the use of synthetic data as a complement to real field samples in the evaluated setting.

When synthetic images are combined with real data, the best-performing methods improve upon the real-only baseline, with the proposed $\text{DB}^{\text{3T}}$ achieving the highest peak balanced accuracy at every resolution for both classifier architectures. This advantage may be related to the use of separate conditioning signals for characteristics shared across grapevine leaves, health-condition information, and instance-specific morphology. Standard single-token DreamBooth ($\text{DB}$) represents these factors through a single learned identifier, while $\text{DB}^{\text{2T}}$ does not explicitly represent the health condition as a separate conditioning factor across the complete dataset. Moreover, both methods are fine-tuned independently for each health condition, requiring three models per fold and preventing information sharing across classes during fine-tuning. By contrast, $\text{DB}^{\text{3T}}$ incorporates all three health conditions into a single model using tokens with different scopes. The ablation results help to distinguish these factors. Removing prior-preservation regularization and introducing shared and instance-level tokens within per-class models ($\text{DB}^{\text{2T}}$) did not provide a consistent advantage over $\text{DB}$ with either classifier, whereas replacing the per-class models with the jointly trained three-level formulation ($\text{DB}^{\text{3T}}$) yielded the highest mean balanced accuracy at every resolution, both at its best synthetic-data proportion and averaged over all mixed proportions. Overall, the results support the proposed strategy as an effective means of generating complementary training data, combining explicit three-level conditioning with shared learning across health conditions.

Experiment~2 compares the proposed strategy with non-generative and generative augmentation methods. With ResNet-18, among the non-generative alternatives, the reference pipeline combining basic geometric and photometric augmentations with dynamic HM achieves the highest mean balanced accuracy at $128 \times 128$ and $256 \times 256$, while TrivialAugment yields similar results, being slightly lower at these resolutions and slightly higher at $512 \times 512$. This suggests that randomly selecting augmentation operations and their magnitudes from a broader set offers no additional benefit under the evaluated settings. One possible explanation is that some transformations alter subtle color variations or local lesion textures that help distinguish the health conditions, reducing their suitability for this task.

The larger performance reductions observed with MixUp and CutMix may similarly be related to the characteristics of the classification task. Downy mildew and spider mite symptoms can share visual patterns such as discolorations and localized spots. Blending complete images with MixUp or inserting rectangular regions with CutMix may therefore produce combinations that are less representative of the appearance and spatial distribution of symptoms in individual leaves. In contrast, basic geometric and photometric augmentations preserve each leaf as an individual sample, while dynamic HM introduces additional variation in image appearance. This combination may explain the stronger performance of the reference pipeline in the present field-acquired dataset.

Among the generative methods, $\text{DB}^{\text{3T}}$ achieves higher balanced accuracy than Sa-CyGAN at every evaluated resolution under the training and generation settings used in this study. Sa-CyGAN performs image-to-image translation, generating each target-domain sample from an existing source image. By contrast, $\text{DB}^{\text{3T}}$ generates images from noise using separate conditioning signals for the grapevine domain, the selected health condition, and instance-level variation. This process is less directly constrained by the morphology of a particular source image and may facilitate a broader range of synthetic leaf variations. The higher downstream classification performance supports the utility of these samples as complementary training data. 

$\text{DB}^{\text{3T}}$ also achieves higher mean balanced accuracy than DataDream at every resolution with both classifiers, and the margin increases with input resolution, from $0.0038$ to $0.0242$ with ResNet-18 and from $0.0145$ to $0.0232$ with ViT-Tiny. Both methods adapt the same pretrained model with LoRA and learn all health conditions within a single model, but they differ in how the classes are represented during fine-tuning and generation. DataDream conditions generation on natural-language class names, relying on the pretrained model's understanding of terms such as downy mildew or spider mite damage, which are likely to be underrepresented in its pretraining data and are visually similar to each other in early stages. In addition, it provides no explicit mechanism to vary instance-level morphology during generation. In contrast, $\text{DB}^{\text{3T}}$ learns dedicated identifiers for the domain and each health condition and introduces instance-level variation through unassigned instance tokens. Because DataDream also differs from $\text{DB}^{\text{3T}}$ in several fine-tuning and generation settings that follow the original method, this comparison should be interpreted as a comparison between complete methods rather than as an isolated ablation of the conditioning strategy.

Experiment~3 extends the evaluation to ViT-Tiny. The proposed $\text{DB}^{\text{3T}}$ again achieves the highest peak balanced accuracy at each input resolution and outperforms all augmentation baselines at the common 1:1 real-to-synthetic ratio. Its gains over the reference pipeline are positive at all three resolutions, although smaller than those obtained with ResNet-18. In contrast, $\text{DB}$ and $\text{DB}^{\text{2T}}$ do not consistently improve upon real-only training with ViT-Tiny. These findings indicate that the benefit of synthetic augmentation depends on both the generative method and the classifier, while supporting the effectiveness of the proposed strategy across the two evaluated architectures.

The effect of input resolution differs between the two backbones. ResNet-18 reaches its highest balanced accuracy at $512 \times 512$, whereas the ViT-Tiny peaks at $256 \times 256$. The latter result may be related to its pretraining resolution and the adaptation required to process larger inputs, although the present experiments do not isolate this effect. These findings suggest that increasing image resolution does not necessarily improve classification performance and that the input resolution should be selected jointly with the classifier.

Across both classifier architectures, the synthetic-data proportion also influences the benefit of augmentation. For $\text{DB}^{\text{3T}}$, a 1:1 real-to-synthetic ratio yields the highest mean balanced accuracy in five of the six combinations of classifier and input resolution, while remaining close to the best result in the remaining setting. Increasing the proportion beyond this point does not consistently improve performance. These findings support the 1:1 ratio as a practical choice for the evaluated task and highlight that the amount of synthetic data should be selected according to its contribution to downstream classification.

Several limitations should be considered when interpreting these findings. The study focuses on grapevine leaves representing a healthy class and two symptomatic health conditions, using data collected in a specific geographic region. This dataset may not capture the full variability associated with different climates, grapevine varieties, symptom progression stages, or acquisition conditions. Evaluation on additional datasets and crop domains would help establish whether the observed benefits extend to other agricultural settings.

A further limitation concerns the comparison with Sa-CyGAN, which reflects the respective training and generation settings of the two methods, including their different generation resolutions. From a practical perspective, diffusion fine-tuning and synthetic-image generation introduce an additional offline data-preparation cost. However, the generated samples can be reused across classifier training runs, and the generative model is not required during classifier deployment.

\section{Conclusion}
\label{sec:conclusion}

This work proposed a three-level token-conditioning scheme for adapting a pretrained diffusion model to generate complementary training data for grapevine health classification under field conditions. The scheme assigns separate tokens to shared grapevine leaf characteristics, health-condition information, and instance-specific morphology. The resulting method, $\text{DB}^{\text{3T}}$, learns all three health conditions within a single diffusion model, enabling information sharing across classes during fine-tuning.

The experiments support the use of the generated images as a complement to real training samples. Training exclusively on synthetic data yielded substantially lower performance than real-only training with both classifier architectures. When combined with real data, $\text{DB}^{\text{3T}}$ achieved the highest peak balanced accuracy among the evaluated DreamBooth-based methods at every input resolution, reaching $0.9311$ with ResNet-18 and $0.9412$ with ViT-Tiny. The ablation showed that removing prior-preservation regularization and using multi-token conditioning within per-class models did not improve upon standard DreamBooth, whereas the jointly trained three-level formulation did. At a common 1:1 real-to-synthetic ratio, $\text{DB}^{\text{3T}}$ also outperformed the reference training pipeline and all evaluated augmentation alternatives, including DataDream, at every resolution with both classifiers. This ratio provided the best result for $\text{DB}^{\text{3T}}$ in five of the six classifier–resolution combinations. The advantage of the proposed method was maintained across both architectures, although the gains over the reference pipeline were smaller with ViT-Tiny.

Future work will examine whether these benefits extend to additional crops, health conditions, geographic regions, and acquisition settings. Beyond agriculture, the three-level conditioning scheme could be explored in other domains where shared visual characteristics, class-specific features, and instance-level variations coexist. Further studies could also examine how the preferred synthetic-data proportion varies across datasets and explore more computationally efficient fine-tuning and generation procedures.

\appendix
\section{Extended Visual Gallery of Synthetic Images}
\label{sec:appendix_gallery}
\setcounter{figure}{0}
\setcounter{table}{0}
\renewcommand{\thefigure}{\thesection.\arabic{figure}}
\renewcommand{\thetable}{\thesection.\arabic{table}}

\begin{figure}[pos=!htbp]
    \centering
    \includegraphics[width=0.9\linewidth]{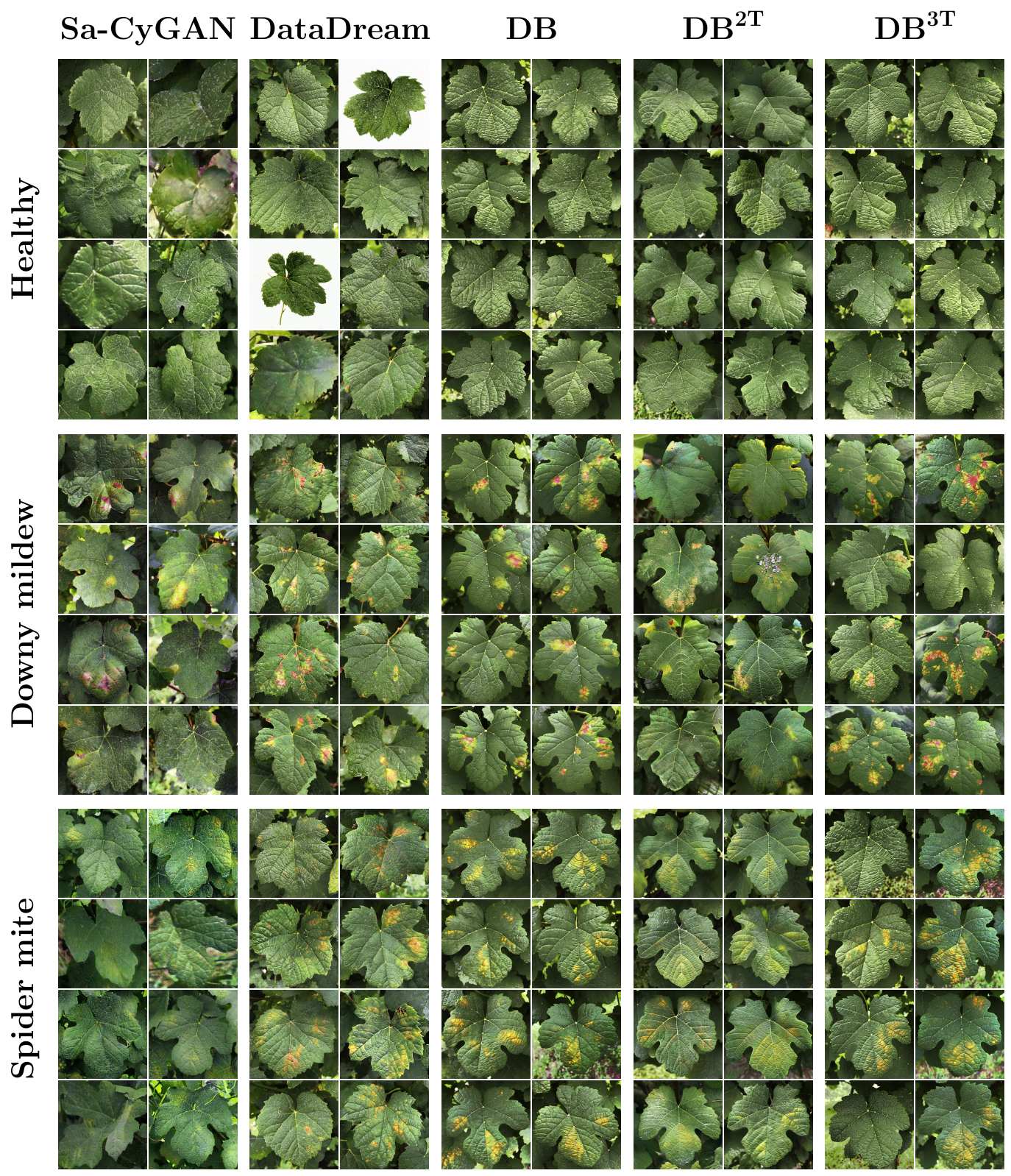}
    \caption{Extended gallery of synthetic grapevine leaf images. Each method is represented by eight randomly selected samples per health condition, arranged in four rows and two columns. Column groups correspond to Sa-CyGAN, DataDream, $\text{DB}$, $\text{DB}^{\text{2T}}$, and $\text{DB}^{\text{3T}}$. From top to bottom, row groups correspond to healthy, downy mildew, and spider mite samples.}
    \label{fig:appendix_extended_gallery}
\end{figure}

Figure~\ref{fig:appendix_extended_gallery} presents additional randomly selected synthetic grapevine leaf images generated for the three health conditions: healthy, downy mildew, and spider mite. The gallery includes samples generated by Sa-CyGAN, DataDream, standard single-token DreamBooth ($\text{DB}$), the two-level multi-token method ($\text{DB}^{\text{2T}}$), and the proposed three-level method ($\text{DB}^{\text{3T}}$).

\section*{Acknowledgments}
This work was supported by grant PID2025-174319OB-I00, funded by MICIU/AEI/10.13039/501100011033 and by ERDF/EU. It was also supported by the European Union Horizon 2020 FET Open program under grant agreement No. 828940, as part of the NoPest project (Novel Pesticides for a Sustainable Agriculture), and by National Funds through FCT – Fundação para a Ciência e a Tecnologia, I.P., under projects UID/04033/2025 – Centre for the Research and Technology of Agro-Environmental and Biological Sciences (\href{https://doi.org/10.54499/UID/04033/2025}{doi:10.54499/UID/04033/2025}) and LA/P/0126/2020 (\href{https://doi.org/10.54499/LA/P/0126/2020}{doi:10.54499/LA/P/0126/2020}). In addition, it was supported by the European Union – NextGenerationEU through projects UID/PRR/04033/2025 (\href{https://doi.org/10.54499/UID/PRR/04033/2025}{doi:10.54499/UID/PRR/04033/2025}) and UID/PRR2/04033/2025 (\href{https://doi.org/10.54499/UID/PRR2/04033/2025}{doi:10.54499/UID/PRR2/04033/2025}). Open access funding provided by Universidad Pública de Navarra.

Regarding individual support, Rubén Pascual was funded by an FPU grant (FPU22/02961), and Inés Hernández received the FPI PhD grant (1150/2020) from Universidad de La Rioja and Gobierno de La Rioja. Rubén Pascual also acknowledges financial support from the Government of Navarra through the ISC Mobility Grant for the research stay associated with this work.

\section*{Declaration of generative AI and AI-assisted technologies in the manuscript preparation process.}

During the preparation of this work, the authors used Claude (Anthropic) to review and improve the grammar, wording, and clarity of the manuscript. After using this tool, the authors reviewed and edited the content as needed and take full responsibility for the content of the published article.

\printcredits

\bibliographystyle{elsarticle-num-names}

\bibliography{Leafs}

\end{document}